\pdfoutput=1
\documentclass[10pt,twocolumn,letterpaper]{article}
\usepackage[pagenumbers]{cvpr}%

\usepackage{cuted}%

\usepackage{currfile}%

\usepackage{caption}%

\makeatletter
\@ifpackageloaded{lineno}{\ifdefined\IfFormatAtLeastTF\IfFormatAtLeastTF{2025-06-01}{%
  \@ifpackagelater{lineno}{2026/03/08}{}{\@ifpackagelater{lineno}{2026/02/16}{%
    \RemoveFromHook{build/column/before}[lineno]%
    \AddToHook{build/column/after}{%
      \setbox\@outputbox\vbox to\ht\@outputbox{%
        \boxmaxdepth\@maxdepth
        \protected@write\@auxout{}{%
          \string\def\string\@LN@column{\if@firstcolumn1\else2\fi}}%
        \unvbox\@outputbox}}%
  }{}}}{}\fi}{}
\makeatother

\usepackage{tikz}
\usetikzlibrary{calc,positioning,arrows.meta,fit,backgrounds,shapes.misc,shapes.geometric}
\definecolor{rbblue}{HTML}{257DE0}\definecolor{rborange}{HTML}{F47230}\definecolor{rbaqua}{HTML}{00B894}
\definecolor{rbyellow}{HTML}{F2A600}\definecolor{rbmagenta}{HTML}{EE7FAC}\definecolor{rbviolet}{HTML}{6A4CE2}
\definecolor{rbred}{HTML}{D02424}\definecolor{rbgreen}{HTML}{1B7F3B}
\definecolor{rbink}{HTML}{191919}\definecolor{rbmute}{HTML}{5F6670}\definecolor{rbline}{HTML}{C9CED6}
\definecolor{rbpale}{HTML}{E3E6EB}\definecolor{rbcard}{HTML}{F6F7F9}
\newcommand{\figfont}{\fontfamily{phv}\selectfont}
\tikzset{
  figtext/.style={font=\figfont\fontsize{7}{8.4}\selectfont,text=rbink,inner sep=0pt},
  figsmall/.style={font=\figfont\fontsize{6}{7.2}\selectfont,text=rbmute,inner sep=0pt},
  fighead/.style={font=\figfont\bfseries\fontsize{7}{8.4}\selectfont,text=rbink,inner sep=0pt},
  flow/.style={-{Stealth[length=4pt,width=4pt]},line width=.8pt,draw=rbmute},
  panel/.style={inner sep=0pt,outer sep=0pt},
  card/.style={draw=rbline,fill=rbcard,line width=.5pt,rounded corners=2pt},
}
\DeclareRobustCommand{\okmark}{\tikz[baseline=-.2ex]\draw[rbgreen,line width=1pt,line cap=round,line join=round] (0,.05) -- (.06,-.01) -- (.17,.13);}
\DeclareRobustCommand{\nomark}{\tikz[baseline=-.2ex]\draw[rbred,line width=1pt,line cap=round] (0,0) -- (.13,.13) (0,.13) -- (.13,0);}
\DeclareRobustCommand{\partmark}{\tikz[baseline=-.2ex]\draw[rbyellow!85!black,line width=1pt,line cap=round] (0,.045) .. controls (.05,.13) and (.11,-.02) .. (.17,.075);}
\usepackage{colortbl}
\DeclareRobustCommand{\bestkey}{{\setlength{\fboxsep}{1.5pt}\colorbox{rbblue!38}{\textbf{best}}}}
\DeclareRobustCommand{\secondkey}{{\setlength{\fboxsep}{1.5pt}\colorbox{rbblue!16}{\underline{second best}}}}
\newcommand{\best}[1]{\cellcolor{rbblue!38}\textbf{#1}}
\newcommand{\second}[1]{\cellcolor{rbblue!16}\underline{#1}}
\definecolor{rbice}{HTML}{0E7FB8}

\usepackage[T1]{fontenc}
\usepackage{array}
\definecolor{cvprblue}{rgb}{0.21,0.49,0.74}
\usepackage[pagebackref,breaklinks,colorlinks,allcolors=cvprblue]{hyperref}

\newcommand{\ours}{RuleBookAD}
\renewcommand{\paragraph}[1]{\vspace{.5em}\noindent\textbf{#1.}}%

\title{\ours: Learning Readable Rule Books for Logical Anomaly Detection}
\author{Seng Hak Leng$^{1,*}$ \quad Odilbek Urmonov$^{2}$ \quad Rizwan Ali Shah$^{2}$ \quad Hyungwon Kim$^{2,*}$\\[.3em]
{\normalsize $^1$Department of Computer Science \quad $^2$Department of Electronics}\\
{\normalsize Chungbuk National University, Cheongju, Republic of Korea}\\[.2em]
{\small\texttt{leng\_senghak@chungbuk.ac.kr, \{odilbek, rizwanali\}@chungbuk.ac.kr, hwkim@cbnu.ac.kr}}\\
{\small $^*$Corresponding authors}}

\begin{document}
\twocolumn[{\renewcommand\twocolumn[1][]{#1}\maketitle\begin{center}
  \vspace{-1.2em}
  \includegraphics[width=.995\textwidth]{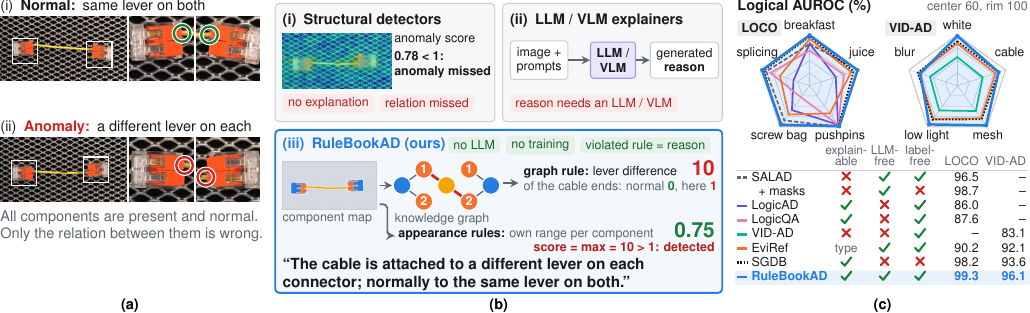}
  \captionof{figure}{\textbf{A logical anomaly and its explanation.} (a) (i) A normal image and (ii) a logical anomaly: the cable is
    connected to a different lever on each side. (b) (i) A structural detector misses it, as every local region looks normal. (ii) Previous
    explainable detectors need a large language or vision-language model (LLM / VLM) to state the reason. (iii) In \ours{}, a rule
    learned from normal images detects and explains it. (c) Logical AUROC on MVTec LOCO AD and VID-AD and what
    each method requires (label-free: no annotations).}
  \label{fig:teaser}
  \vspace{.6em}
\end{center}
}]
\begin{abstract}
A logical anomaly violates a constraint on the components of an object, such as a missing screw or a cable connected to the wrong lever,
although each component appears normal. Most detectors output only an anomaly score or map, and methods that explain their decisions in
natural language rely on a large language model (LLM) or on component annotations. We propose \ours{}, a training-free method that learns
a readable rule book from normal images, so that each violated rule explains an anomaly in one sentence. It segments each image into named
components and represents it as a knowledge graph, whose nodes hold the counts, sizes and colors of the components and whose edges hold geometric relations, such as offsets and contacts. Every attribute that is stable across the normal images becomes a graph rule,
with a tolerance derived from the number of rules and images. One appearance rule per component also detects structural anomalies, such as
scratches or stains, and as all rules share one scale, the anomaly score is the highest violation score, with no fitted threshold. Without network
training, an LLM or image annotations, \ours{} achieves state-of-the-art image-level AUROC on MVTec LOCO AD (97.6\%) and VID-AD (96.1\%).
On MVTec LOCO AD, the graph rules detect 99\% of the logical anomalies, and for 85.8\% of these, the rule with the highest violation score identifies the anomalous component. Code is available at \href{https://github.com/LengSenghak/RuleBookAD}{\nolinkurl{github.com/LengSenghak/RuleBookAD}}.%
\end{abstract}

\section{Introduction}
\label{sec:intro}

Industrial anomaly detection is usually formulated as an unsupervised task that relies solely on normal training images, as defective
samples are scarce and their failure modes are rarely known a priori. Anomalies are commonly divided into two kinds~\cite{bergmann2022loco}.
A \emph{structural} anomaly, such as a scratch, a dent, a stain or contamination, changes the local appearance of an object. A
\emph{logical} anomaly violates a constraint on the number, size, position, orientation, color or combination of its \emph{components}, such as the screws and nuts in a bag. For structural
anomalies, existing methods frequently exceed 99\% image-level AUROC on MVTec AD~\cite{bergmann2019mvtec,roth2022patchcore,guo2025dinomaly}.
Logical anomalies are more difficult, because each component appears normal and only their combination is wrong. In \cref{fig:teaser}a,
the cable is connected to a different lever on each side: every local region looks normal, and the fault appears only when the relationship between
the components is examined.\looseness=-1

In industrial production lines, anomaly detection alone is insufficient; operators also require actionable fault localization and the
diagnostic context needed to perform corrective actions. Most logical anomaly detectors segment the image into components and compare them
with those of normal images~\cite{kim2024psad,hsieh2024csad,fucka2025salad,zhang2026logico}, but they output only an anomaly score or an
anomaly map. Methods based on large language models (LLMs) explain their decisions in natural language~\cite{jin2025logicad,kwon2025logicqa}.
However, these models are costly and slow for real-time inspection, and they can misread the positions and counts of components unless
the prompts describe them~\cite{jin2025logicad}. Explicit rules avoid this problem, as each rule can be read and
verified, but the existing rule-based methods train a segmentation network~\cite{dahmardeh2026neuralrules} or need component annotations
and manually specified constraints~\cite{ji2026sgdb}.\looseness=-1

\begin{figure*}[t]
  \centering
  \includegraphics[width=.995\textwidth]{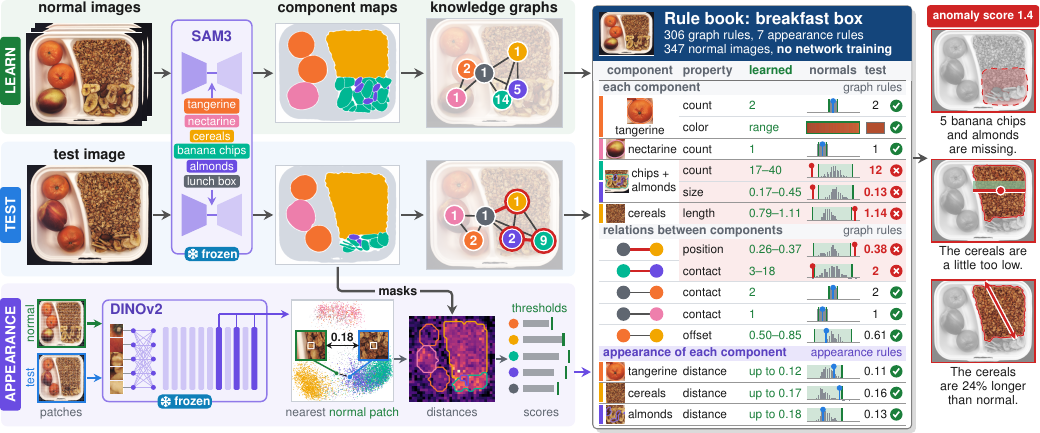}
  \caption{\textbf{Overview of \ours.} Learning phase: a frozen segmentation model, prompted with the component names, turns normal
    images into component maps and knowledge graphs; stable attributes become graph rules. Test phase: a test image's graph is checked
    against every rule. Appearance rules: each patch's distance to its nearest normal patch, in frozen DINOv2 features, is compared with
    a tolerance per component. The highest violation score is the anomaly score, and violated rules (red) become sentences, shortened
    here.}
  \label{fig:architecture}
\end{figure*}

Our approach is motivated by manual inspection, in which an inspector follows a checklist with entries such as ``15 pushpins, one per
compartment'' or ``the cable is 4.6 to 8.6 lever sizes long''. Each check is simple and identifies the fault when it
fails. Our proposed \ours{} learns such a checklist, which we call a \emph{rule book}, from normal images (\cref{fig:architecture}). A
pretrained segmentation model locates the components by their names, and each image is represented as a knowledge graph, whose nodes store
attributes of the components, such as their count, size and color, and whose edges store relations, such as offsets and contacts. Every attribute that remains stable across the normal images becomes a \emph{graph rule} with its own
normal range. As scratches or stains can leave the graph unchanged, one \emph{appearance rule} per component also compares its patches with
normal patches. The \emph{violation score} of a rule, scaled so that 1 marks the edge of its normal range, measures how far an image lies outside it.
The anomaly score is the highest violation score, with a decision threshold of 1, and the violated rules form the
explanation.\looseness=-1

Our contributions are as follows:
\begin{itemize}
  \item We propose \ours{}, a training-free method whose rule book, learned from the knowledge graphs of normal images, detects and explains logical anomalies.
  \item We build the rule book automatically: normal ranges are prediction intervals corrected for the number of rules, so the decision threshold of 1 is not fitted to any data, and a rule is kept only if it holds on held-out normal images.
  \item We introduce appearance rules with a tolerance per component on the scale of the graph rules, so that one score covers both kinds of anomalies without fusion weights between graph and appearance rules.
  \item \ours{} achieves state-of-the-art image-level AUROC on MVTec LOCO AD (97.6\%) and VID-AD~\cite{nakata2026vidad} (96.1\%), 0.4 and
    2.5 points above the previous best. On MVTec LOCO AD, graph rules detect 99\% of logical anomalies, and for 85.8\% of these,
    the rule with the highest violation score identifies the anomalous component.
\end{itemize}

\section{Related Work}
\label{sec:related}

\paragraph{Structural anomaly detection} Most methods model the local appearance of normal images, either by comparing patch features with
a memory bank or a feature distribution~\cite{defard2021padim,roth2022patchcore}, or by training a network that fails to reproduce
anomalies~\cite{deng2022rd4ad,batzner2024efficientad,guo2025dinomaly}, increasingly built on frozen foundation-model
features~\cite{oquab2024dinov2,lendering2026subspacead}. PatchCore~\cite{roth2022patchcore}, for example, scores each test patch by its distance to the nearest normal patch and applies one threshold to the whole image. Such local scores often miss
anomalies in which every patch appears normal. Our appearance rules keep this
distance but judge each component against its own normal range.\looseness=-1

\paragraph{Logical anomaly detection} MVTec LOCO AD~\cite{bergmann2022loco} introduced logical anomalies, and VID-AD~\cite{nakata2026vidad}
extends them to varying capture conditions. Early methods add a global view of the image to a local
detector~\cite{bergmann2022loco,batzner2024efficientad,sugawara2024puad,cohen2024sinbad}, but a whole-image feature captures counts and
positions only implicitly. Component-based methods make them explicit by comparing the counts, histograms or features of components
against normal images. ComAD~\cite{liu2023comad} clusters frozen features into components, which need not match the true ones, so later methods train a segmentation or feature network~\cite{kim2024psad,hsieh2024csad,fucka2025salad,zhang2026logico}. Recent methods avoid this training with promptable segmentation
models~\cite{peng2025samlad,li2026calibrated,huang2026eviref}, and LogSAD and OWA-LAD~\cite{zhang2025logsad,huang2026owalad} further let
an LLM propose the components or rules. All these methods, however, merge their evidence into one anomaly score that does not reveal which
constraint failed. \ours{} is also training-free but keeps every constraint as a separate rule with its own normal
range.\looseness=-1

\paragraph{Explainable anomaly detection} To state what is wrong, recent methods use a VLM with a logic
reasoner~\cite{jin2025logicad}, a generated checklist~\cite{kwon2025logicqa} or program~\cite{zhang2025logicode}, or fine-tune
it~\cite{li2025ladreasoner,zhang2026logicls}, at the cost of a large model at test time. Methods without an LLM explain only part
of the decision: ComAD~\cite{liu2023comad} relates an anomaly to component measurements, Calibrated Fusion~\cite{li2026calibrated} reports
the component with a wrong count, and EviRef~\cite{huang2026eviref} scores three constraint kinds separately.
NeSy-LAD~\cite{dahmardeh2026nesylad,dahmardeh2026neuralrules} learns rules from normal images and reports each violated one with its observed and expected values. However, it relies on training a segmentation network, uses fixed ranges of one to three standard deviations, and averages all rules with validation-tuned weights. SGDB~\cite{ji2026sgdb} has an LLM describe its violated constraints, which are specified manually and need component annotations for each task. \ours{} states its violated rules with templates instead of an LLM, needs no annotations or tuned rule weights, and sets each tolerance by the number of rules and images.\looseness=-1

\section{Method}
\label{sec:method}

As shown in \cref{fig:architecture}, the learning phase segments normal images into \emph{component maps}, which assign each pixel to at most
one component, and converts them into knowledge graphs whose stable attributes become graph rules. In the test phase, an image is checked against every rule.\looseness=-1

\subsection{Problem Formulation}
\label{sec:problem}

Let $\mathcal{D}$ be a set of normal images of one category. From $\mathcal{D}$, we learn a \emph{rule book} $\mathcal{B}$. Each rule $r$
measures one quantity $x_r(I)$ of an image $I$, such as the number of tangerines, and has a normal range $[a_r,b_r]$ around a center $m_r$: the median of $x_r$ over the
normal images, or 0 if $x_r$ is a distance to normal data.
Its \emph{violation score}, or simply violation, is the deviation from the center, divided by the distance from the center to the edge of the range on the same side,
\begin{equation}
  v_r(I) = \begin{cases} \dfrac{x_r(I)-m_r}{b_r-m_r} & \text{if } x_r(I)\geq m_r , \\[1.2ex] \dfrac{m_r-x_r(I)}{m_r-a_r} & \text{otherwise.} \end{cases}
  \label{eq:violation}
\end{equation}
Thus $v_r(I)=1$ at the edge of the range and $v_r(I)>1$ outside it, whatever the unit of $x_r$, so the violations of different rules are
comparable. The anomaly score is the highest violation score,
\begin{equation}
  s(I) = \max_{r\in\mathcal{B}} v_r(I) ,
  \label{eq:problem}
\end{equation}
and $I$ is anomalous if $s(I)>1$. The decision threshold of 1 is not fitted to any data: it is the edge of every normal range, whose width is
learned from normal images alone. The violated rules, stated as sentences, form the explanation.\looseness=-1

\paragraph{Inputs} Besides $\mathcal{D}$, the method requires the component names, a few candidate text prompts per component (such as
``tangerine'' or ``mandarin''), and optionally their normal counts, the number of each component in a normal image. The candidate prompts are based on normal images only. Prompts and counts define no rules; they only guide the segmentation
and the choice of training images.\looseness=-1

\begin{figure*}[t]
  \centering
  \includegraphics{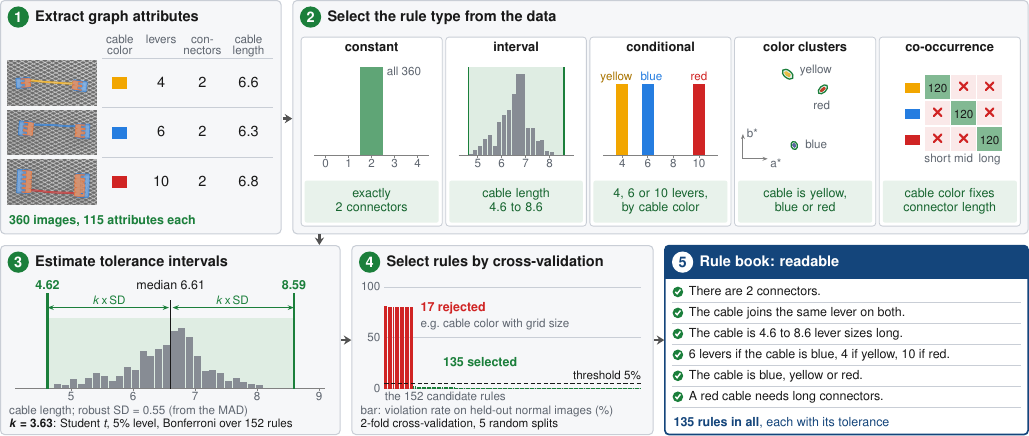}
  \caption{\textbf{Rule book construction.} (1) Graph attributes; (2) a rule type per attribute; (3) a tolerance interval of
    $k$ robust standard deviations (SD) around the median, with $k$ set by the number of rules and images; (4) removal of rules failing
    on held-out images; (5) the rule book.}
  \label{fig:learn}
\end{figure*}

\subsection{Component Segmentation}
\label{sec:maps}

A text-prompted segmentation model returns scored masks of the \emph{instances} (occurrences) of each component, such as the two
tangerines; masks below a score threshold are discarded. As masks of different components can claim the same pixels, we then place them in order of decreasing score,
each taking only the free pixels, unless two components overlap by design, such as a bottle and its label.\looseness=-1

\paragraph{Prompt and image selection} A prompt that works in one category can fail in another, so the prompts and the
score threshold are chosen on the normal training images: each component in turn tries its candidates, and a change is kept only if more
images then have the normal count of every component. All components are judged together, as one wrong mask corrupts every relation
that involves it. Without given counts,
the most frequent count of each component serves as its normal count. A wrong map widens the ranges learned from it, so the graph rules are
learned only from the $n$ images whose counts are all normal, topped up to a minimum of $n_{\min}$ images by those with the fewest wrong counts, so that every range rests on enough data.\looseness=-1

\subsection{Knowledge Graph}
\label{sec:graph}

The nodes of the graph are the components, and its edges are their pairwise relations. A node stores the count, size (area, length, extent of the bounding box), shape (orientation,
holes, number of separate pieces), color and text, such as the word on a label, of the instances of its component. An edge
stores the \emph{offset} between the centroids of two components, their \emph{contact} (how many instances of one touch the other), the
position of one within the other, and the \emph{occupancy} of a container, such as the number of pushpins per compartment. An instance smaller than a fraction $\eta$ of the median instance of its component is ignored as
a mask fragment; $\eta$ is low enough that small instances, such as a broken piece, are kept. As components may touch by chance, a contact edge, like any structural fact of the graph, is kept only if it holds in a share $\rho$ of normal images.\looseness=-1

\paragraph{Joint nodes} Some constraints concern a group of components: banana chips and almonds share one compartment, so the more space
the chips take, the less remains for the almonds. A joint node treats such a group as one component with its own count and size. It is
added for two components whose areas are strongly negatively correlated over the normal images, or that almost never occur together.\looseness=-1

\paragraph{Relative units} Sizes in pixels change with the camera distance, so a length $\ell$ and an area $a$ of component $c$ are
measured relative to another component,
\begin{equation}
  \tilde{\ell} = \ell / u , \qquad \tilde{a} = a / u^2 ,
  \label{eq:units}
\end{equation}
where $u$ is the size (square root of the median instance area) of a reference component, the other component whose size varies
least over the normal images. A change of camera distance cancels
out, whereas a change of $c$ itself, such as a screw that is too long, remains. Likewise, colors are measured relative to the other components, which reduces the effect of lighting.\looseness=-1

\subsection{Rule Book Construction}
\label{sec:rules}

\begin{figure*}[t]
  \centering
  \includegraphics{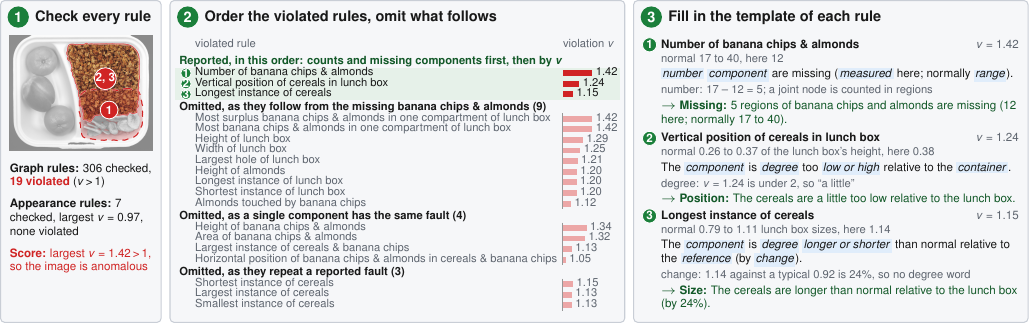}
  \caption{\textbf{Explanation generation.} For the image of \cref{fig:architecture}: (1) checking every rule; (2) ordering the
    violated rules, counts first, omitting those that follow from or repeat a reported fault (\& joins a joint node); (3) filling each
    reported rule's template (slots in blue).}
  \label{fig:explain}
\end{figure*}

As illustrated in \cref{fig:learn}, the graph rules are built in five steps.

\paragraph{Candidate rules (step 1)} An attribute that is absent from most images cannot be estimated reliably, so every attribute present
in at least half of the $n$ images yields one candidate rule; colors must be present in a share $\rho$, as a color cluster needs more
samples. Categorical attributes, such as a cable color or the word on a label, take one of a few values. Two of them are dependent if one
largely determines the other, as measured by their normalized mutual information, and every dependent pair yields a co-occurrence candidate.\looseness=-1

\paragraph{Rule types (step 2)} An integer that is the same in all normal images, such as the number of connectors, yields a
\emph{constant} rule with violation $10\,|x-m|$: any deviation is a certain fault, so one unit already gives a violation of 10, ranking it before borderline violations of other rules. Any other number yields an \emph{interval} rule with the normal range $m\pm k\sigma$, where $m$ is the median, $k$ the
tolerance and $\sigma$ the median absolute deviation, scaled to equal the standard deviation for Gaussian data but robust to wrong maps.
\Cref{eq:violation} then simplifies to
\begin{equation}
  v_r(I) = \frac{|x(I)-m|}{k\,\sigma} .
  \label{eq:interval}
\end{equation} If an attribute has a low variance across normal images, its deviation $\sigma$ approaches 0, and the range
$m\pm k\sigma$ becomes so narrow that the pixel noise of a mask boundary alone would violate the rule. We therefore bound $\sigma$ from
below by a small fraction $\varepsilon$ of the median, $\sigma\geq\varepsilon\,|m|$. Values forming separate groups, such as two screw lengths, get one $m$ and $\sigma$ per group, with their
number chosen by the Bayesian information criterion (BIC), and an image uses its closest group. A \emph{conditional} rule, used when a categorical attribute explains most of a number's variation, gives each value its own
$m$ and $\sigma$: a blue cable requires 6 levers, a red one 10.
A \emph{color} rule divides the Mahalanobis distance to the nearest cluster of normal colors, such as the three cable colors, by the
tolerance; clusters come from a Gaussian mixture sized by the BIC. A \emph{co-occurrence} rule allows only the combinations of two
dependent attributes that recur in normal images, such as a cable color with its connector length; other combinations have no distance to the allowed ones and get a fixed violation of 3, above 1 but below a constant-rule fault.\looseness=-1

\paragraph{Tolerance (step 3)} A normal image must satisfy all rules at once. If each of the $R$ candidate rules allowed a share $\alpha$ of normal values
outside its range, the chance that a normal image violates some rule would grow with $R$. Each rule therefore receives the significance
level $\alpha/R$ (Bonferroni correction), and $k$ is the factor of the prediction interval for one new image,
\begin{equation}
  k = t_{n-1,\,1-\alpha/(2R)}\,\sqrt{1+1/n} ,
  \label{eq:tolerance}
\end{equation}
where $t_{n-1,p}$ is the $p$-quantile of Student's $t$ distribution. The $t$ quantile accounts for the uncertainty of $\sigma$ and
$\sqrt{1+1/n}$ for that of $m$, so the range widens when few images are available. If the normal values spread further on one side, $k$ is
widened on that side to their $1-\alpha/(2R)$ quantile. Color rules use the $\chi$ distribution of the Mahalanobis distance instead of $t$. Varying integers, such as a count
of one to three, and co-occurrences take too few values for $\sigma$ to be meaningful, so their range keeps the central share of their normal values.\looseness=-1

\paragraph{Rule selection (step 4)} Some candidates hold only on the images they were learned from, \eg, when a rare variant is
absent among them. We therefore measure how often each rule is
violated by normal images it was not learned from. In each of $S$ random splits, $\mathcal{D}$ is partitioned into $F$ folds
$\mathcal{D}_{s,f}$, and $v_r^{s,f}$ is the violation score of rule $r$ learned from $\mathcal{D}\setminus\mathcal{D}_{s,f}$. The
\emph{violation rate} of $r$ is the share of held-out images that violate it, in the worst fold and averaged over the splits,
\begin{equation}
  \bar{e}_r = \frac{1}{S}\sum_{s=1}^{S}\,\max_{f}\,\frac{\bigl|\{I\in\mathcal{D}_{s,f} : v_r^{s,f}(I)>1\}\bigr|}{|\mathcal{D}_{s,f}|} .
  \label{eq:violrate}
\end{equation}
The tolerances allow a normal image to violate some rule with probability at most $\alpha$, so a rule is excluded if
$\bar{e}_r$ or its violation rate on separate normal validation images exceeds $\alpha$. The remaining rules form the rule book (step 5).\looseness=-1

\begin{table*}[t]
  \centering
  \footnotesize
  \setlength{\tabcolsep}{2.4pt}
  \caption{\textbf{Logical anomaly detection}, image-level AUROC (\%): \bestkey{} and \secondkey. LOCO mean: average of logical and
    structural. Explainable: states what is wrong in words or numbers (\partmark: only the kind of constraint, a count or a single check).
    LLM-, annotation- and training-free: no (multimodal) LLM at any stage, no component masks or image labels, no network training. $^\dagger$: trained with supervised component masks. --: not reported.}
  \label{tab:main}
  \begin{tabular}{llcccc@{\hspace{8pt}}ccc@{\hspace{8pt}}cccccc}
\toprule
& & Explain- & LLM- & Annotation- & Training- & \multicolumn{3}{c@{\hspace{8pt}}}{MVTec LOCO AD} & \multicolumn{6}{c}{VID-AD} \\
\cmidrule(r{8pt}){7-9} \cmidrule{10-15}
Method & Venue & able & free & free & free & Logical & Structural & Mean & White & Cable & Mesh & Low & Blur & Mean \\
\midrule
\multicolumn{15}{l}{\emph{Training-based methods}} \\
EfficientAD~\cite{batzner2024efficientad} & WACV 2024 & \nomark & \okmark & \okmark & \nomark & 86.8 & 94.7 & 90.7 & 57.1 & 51.5 & 58.8 & 58.8 & 59.9 & 57.2 \\
GCAD~\cite{bergmann2022loco} & IJCV 2022 & \nomark & \okmark & \okmark & \nomark & 86.0 & 80.7 & 83.4 & -- & -- & -- & -- & -- & -- \\
PUAD~\cite{sugawara2024puad} & ICIP 2024 & \nomark & \okmark & \okmark & \nomark & 92.0 & 94.1 & 93.1 & -- & -- & -- & -- & -- & -- \\
PSAD~\cite{kim2024psad} & AAAI 2024 & \nomark & \okmark & \nomark & \nomark & 98.1 & 91.6 & 94.9 & -- & -- & -- & -- & -- & -- \\
CSAD~\cite{hsieh2024csad} & BMVC 2024 & \nomark & \okmark & \okmark & \nomark & 96.7 & 94.0 & 95.3 & 87.8 & 76.1 & 83.5 & 81.0 & 81.0 & 81.9 \\
SALAD~\cite{fucka2025salad} & ICCV 2025 & \nomark & \okmark & \okmark & \nomark & 96.5 & 95.7 & 96.1 & -- & -- & -- & -- & -- & -- \\
SALAD$^\dagger$~\cite{fucka2025salad} & ICCV 2025 & \nomark & \okmark & \nomark & \nomark & \second{98.7} & 95.8 & \second{97.2} & -- & -- & -- & -- & -- & -- \\
LogiCo~\cite{zhang2026logico} & ECCV 2026 & \nomark & \okmark & \okmark & \nomark & 96.5 & \second{96.0} & 96.3 & 80.4 & 82.4 & 81.9 & 86.5 & 77.3 & 81.7 \\
LogiCo+~\cite{zhang2026logico} & ECCV 2026 & \nomark & \okmark & \okmark & \nomark & 97.1 & \best{96.2} & 96.7 & -- & -- & -- & -- & -- & -- \\
NeSy-LAD~\cite{dahmardeh2026neuralrules} & ICPRW 2026 & \okmark & \okmark & -- & \nomark & 94.4 & 79.5 & 86.9 & -- & -- & -- & -- & -- & -- \\
VID-AD~\cite{nakata2026vidad} & arXiv 2026 & \nomark & \nomark & \okmark & \nomark & -- & -- & -- & 82.5 & 81.1 & 84.8 & 84.2 & 82.6 & 83.1 \\
SGDB~\cite{ji2026sgdb} & arXiv 2026 & \okmark & \nomark & \nomark & \nomark & 98.2 & -- & -- & \second{94.9} & \second{94.1} & 92.8 & \second{93.2} & \best{92.8} & \second{93.6} \\
\midrule
\multicolumn{15}{l}{\emph{Training-free methods}} \\
PatchCore~\cite{roth2022patchcore} & CVPR 2022 & \nomark & \okmark & \okmark & \okmark & 79.7 & 87.7 & 83.7 & 49.5 & 50.3 & 49.9 & 49.0 & 52.8 & 50.3 \\
ComAD~\cite{liu2023comad} & AEI 2023 & \partmark & \okmark & \okmark & \okmark & 87.7 & -- & -- & 79.3 & 78.5 & 76.8 & 76.7 & 81.0 & 78.5 \\
ComAD+PatchCore~\cite{liu2023comad} & AEI 2023 & \partmark & \okmark & \okmark & \okmark & 89.4 & 90.9 & 90.1 & 65.2 & 58.6 & 64.1 & 62.2 & 65.6 & 63.2 \\
SINBAD~\cite{cohen2024sinbad} & TMLR 2024 & \nomark & \okmark & \okmark & \okmark & 91.2 & 85.5 & 88.3 & 81.0 & 82.9 & 80.6 & 79.4 & 84.9 & 81.8 \\
SAM-LAD~\cite{peng2025samlad} & KBS 2025 & \nomark & \okmark & \okmark & \okmark & 95.8 & 85.5 & 90.7 & -- & -- & -- & -- & -- & -- \\
LogicAD~\cite{jin2025logicad} & AAAI 2025 & \okmark & \nomark & \okmark & \okmark & 86.0 & -- & -- & -- & -- & -- & -- & -- & -- \\
LogicQA~\cite{kwon2025logicqa} & ACL 2025 & \okmark & \nomark & \okmark & \okmark & 87.6 & -- & -- & -- & -- & -- & -- & -- & -- \\
LogSAD~\cite{zhang2025logsad} & CVPR 2025 & \partmark & \nomark & \okmark & \okmark & 89.3 & 91.6 & 90.4 & 71.4 & 71.3 & 71.9 & 76.8 & 69.4 & 72.2 \\
Calibrated Fusion~\cite{li2026calibrated} & PRCV 2026 & \partmark & \okmark & \okmark & \okmark & 89.0 & 95.9 & 92.5 & -- & -- & -- & -- & -- & -- \\
OWA-LAD~\cite{huang2026owalad} & arXiv 2026 & \nomark & \nomark & \okmark & \okmark & -- & -- & 92.3 & 91.1 & 91.8 & \second{93.5} & 90.2 & 85.9 & 90.5 \\
EviRef~\cite{huang2026eviref} & arXiv 2026 & \partmark & \okmark & \okmark & \okmark & 90.2 & -- & -- & 93.0 & 91.6 & 91.8 & 92.3 & \second{91.7} & 92.1 \\
\midrule
\rowcolor{rbblue!7}\textbf{\ours{} (ours)} &  & \okmark & \okmark & \okmark & \okmark & \best{99.3} & 95.9 & \best{97.6} & \best{99.1} & \best{94.2} & \best{98.7} & \best{97.8} & 90.7 & \best{96.1} \\
\bottomrule
\end{tabular}

  \vspace{-6pt}
\end{table*}

\begin{table}[t]
  \centering
  \footnotesize
  \setlength{\tabcolsep}{4.5pt}
  \caption{\textbf{Structural anomaly detection} on MVTec AD and VisA, image-level AUROC (\%). Marks, colors and sources as in
    \cref{tab:main}.}
  \label{tab:structural}
  \begin{tabular}{lccc}
\toprule
Method & Training-free & MVTec AD & VisA \\
\midrule
\multicolumn{4}{l}{\emph{Appearance-based methods}} \\
PatchCore~\cite{roth2022patchcore} & \okmark & 99.1 & 94.9 \\
SubspaceAD~\cite{lendering2026subspacead} & \okmark & 99.1 & 98.2 \\
SimpleNet~\cite{liu2023simplenet} & \nomark & \best{99.6} & 87.9 \\
EfficientAD~\cite{batzner2024efficientad} & \nomark & 99.1 & 98.1 \\
INP-Former~\cite{luo2025inpformer} & \nomark & \second{99.5} & 98.4 \\
Dinomaly~\cite{guo2025dinomaly} & \nomark & \best{99.6} & \best{98.9} \\
\midrule
\multicolumn{4}{l}{\emph{Logical anomaly detection methods}} \\
PUAD~\cite{sugawara2024puad} & \nomark & 98.5 & 96.9 \\
PSAD~\cite{kim2024psad} & \nomark & 98.0 & 90.3 \\
CSAD~\cite{hsieh2024csad} & \nomark & 95.8 & 90.6 \\
LogSAD~\cite{zhang2025logsad} & \okmark & 97.2 & 97.6 \\
SALAD~\cite{fucka2025salad} & \nomark & 98.8 & 97.9 \\
LogiCo~\cite{zhang2026logico} & \nomark & \best{99.6} & \second{98.5} \\
OWA-LAD~\cite{huang2026owalad} & \okmark & 97.5 & 97.2 \\
\midrule
\rowcolor{rbblue!7}\textbf{\ours{} (ours)} & \okmark & 97.5 & 96.6 \\
\quad appearance rules only & \okmark & 98.6 & 97.7 \\
\bottomrule
\end{tabular}

  \vspace{-6pt}
\end{table}

\subsection{Appearance Rules}
\label{sec:appearance}

Structural anomalies can leave every graph attribute unchanged, so we add one appearance rule per component, including the background,
each with a normal range of its own. A frozen pretrained vision transformer describes each patch
of a regular grid by a feature vector. Before feature extraction, the image colors are scaled to match the mean component color of the normal images,
which removes global lighting changes. The features of several layers are concatenated after feature
recentering~\cite{guo2025dinomaly2}, which subtracts the class token of each layer from its patch tokens and so describes a patch
relative to its own image. Each patch is assigned to the
smallest component that covers at least a quarter of it, so that small components keep border patches. Its distance is one minus its
cosine similarity to the nearest patch in a memory bank of representative normal patch
features~\cite{roth2022patchcore}. The normal range of component $c$ extends
from 0 to a tolerance $\tau_c$. With the center at 0, \cref{eq:violation} gives the violation of the appearance rule of component $c$,
\begin{equation}
  v^{\mathrm{app}}_c(I) = D_c(I) / \tau_c .
  \label{eq:appearance}
\end{equation}
$D_c$, the mean of the few largest patch distances of $c$, responds to a small
defect but not to one noisy patch. The tolerance $\tau_c$ is the $1-\alpha/K$ quantile of $D_c$ over the normal images, dividing $\alpha$
among the $K$ components; each normal image is scored against a bank without its own patches, which would otherwise underestimate its
distances. In \cref{fig:architecture}, a distance of 0.14 is normal for the cereals but anomalous for the tangerines, which one threshold
per image cannot express.\looseness=-1

\subsection{Scoring and Explanation}
\label{sec:score}

As all rules share the scale of \cref{eq:violation}, the maximum in \cref{eq:problem} needs no fusion weights between graph and appearance rules, and reflects that one
violated constraint makes an object defective. A template converts each violated rule into a
sentence with the component, the measured value, the normal range and a degree word, such as ``a little''. One fault often violates many
rules; a missing component also changes areas, offsets and contacts. Missing or extra components are therefore reported first, and violations that follow from them are omitted. The other violated
rules follow in order of decreasing violation. For brevity, at most three sentences describe graph rules, and one more names the component with the largest
appearance violation. In \cref{fig:explain}, 16 of the 19 violated graph rules are omitted.\looseness=-1

\section{Experiments}
\label{sec:experiments}

\subsection{Experimental Setup}
\label{sec:setup}

\paragraph{Datasets} \emph{MVTec LOCO AD}~\cite{bergmann2022loco} contains five categories and 1,568 test images, normal or with a logical or
structural anomaly. \emph{VID-AD}~\cite{nakata2026vidad} contains ten scenes with logical anomalies, each captured under five conditions:
white, cable or mesh background, low light, or blur. This gives 50 tasks with 50 normal training images each. \emph{MVTec
AD}~\cite{bergmann2019mvtec} (15 categories) and \emph{VisA}~\cite{zou2022visa} (12 categories) test whether the method also handles purely
structural anomalies. Following previous work, we report the image-level AUROC of the score in \cref{eq:problem}, averaged over categories.
To evaluate the explanations, we also report how often the rule with the highest violation score identifies the anomalous component on
MVTec LOCO AD and checks the right kind of constraint on VID-AD, following EviRef~\cite{huang2026eviref}.\looseness=-1

\paragraph{Implementation details} All datasets share one configuration; only the component names, prompts and counts differ between categories, and the prompts,
tolerances and rules of every category are derived from its normal images. The components are segmented with SAM3~\cite{carion2026sam3},
and TrOCR~\cite{li2023trocr} reads text. The appearance rules use DINOv2 ViT-B/14 with registers~\cite{oquab2024dinov2,darcet2024registers}
on images resized to $448\times448$ pixels, giving $32\times32$ patch features that combine layers 8, 10 and 12. The memory bank keeps
10\% of the normal patches by greedy coreset selection~\cite{roth2022patchcore}, and $D_c$ averages the three largest patch distances.
The significance level $\alpha$ is set to 0.05, the fragment fraction $\eta$ to 0.2, the presence share $\rho$ to 0.9,
the deviation floor $\varepsilon$ to 0.02, the minimum number of images $n_{\min}$ to 100 and the number of cross-validation splits $S$
to 5, each with $F=2$ folds. Rule selection uses the validation images of MVTec LOCO AD and, for the
other datasets, which have no validation set, 20\% of the training images. We report means over five random seeds of the rule selection. On one RTX 4090 GPU, an image takes 0.36 to 0.79\,s, of which checking the rules and writing
sentences takes 11\,ms.\looseness=-1

\begin{figure*}[t]
  \centering
  \includegraphics{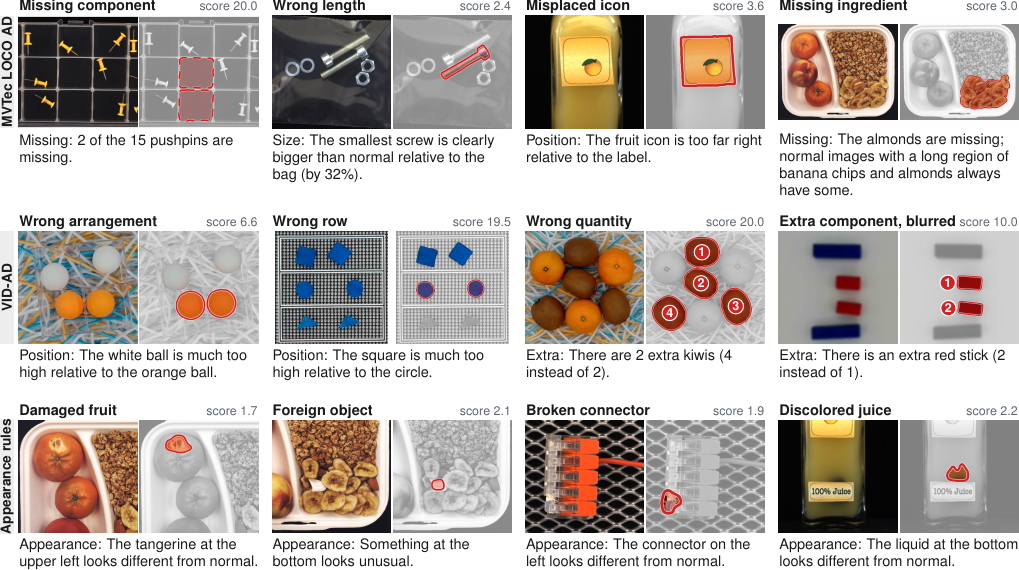}
  \caption{\textbf{Qualitative results of \ours.} Logical anomalies of MVTec LOCO AD and VID-AD, and structural anomalies
    detected by appearance rules. Left: test image; right: components named by the first sentence. Scores above 1 indicate anomalies.}
  \label{fig:qualitative}
\end{figure*}

\subsection{Main Results}
\label{sec:main}

\paragraph{MVTec LOCO AD and VID-AD} \Cref{tab:main} shows that \ours{} achieves the highest image-level AUROC on both benchmarks
without network training, annotations or an LLM. On MVTec LOCO AD, it reaches 99.3\% on logical anomalies and a
mean of 97.6\%. It surpasses every training-based method, including SALAD with supervised component maps (97.2\%) and LogiCo+ (96.7\%),
and leads the training-free methods by 5.1 points, although the next two, Calibrated Fusion (92.5\%) and OWA-LAD (92.3\%), use the same
segmentation model. On structural anomalies, it reaches 95.9\%, tied for the best training-free result and 0.3
points below LogiCo+. On VID-AD, it reaches 96.1\%, 2.5 points above SGDB (93.6\%), which trains on component annotations, and 4.0 points
above the best training-free method, EviRef (92.1\%).\looseness=-1

\paragraph{MVTec AD and VisA} Although designed for logical anomalies, \ours{} reaches 97.5\% on MVTec AD and 96.6\% on VisA
(\cref{tab:structural}), within 2.3 points of the best structural detector, Dinomaly (99.6\% and 98.9\%). Its appearance rules alone reach 98.6\% and 97.7\%, so on purely structural anomalies the graph rules cost about one
point.\looseness=-1

\paragraph{Explanation quality}\label{sec:explanations} Each explanation in \cref{fig:qualitative} names the anomalous component, the kind of fault and, where the rule allows it, the amount,
in a sentence that can be checked against the image. Count rules report missing and extra instances exactly, and position rules state how one component is displaced relative to another. The appearance rules locate structural defects but state only which component looks different, not what the defect
is. On MVTec LOCO AD, the rule with the highest violation score
identifies the anomalous component in 85.8\% of the logical anomalies that the graph rules detect, whereas the appearance rule with the
highest violation score identifies it in only 24.7\%, as a logical anomaly rarely changes how a component looks. On VID-AD, the rule with
the highest violation score checks the same kind of constraint as the anomaly for 71.7\% of the anomalies, close to the 72.7\% of
EviRef, which scores each kind of constraint separately.\looseness=-1

\subsection{Ablation Study}
\label{sec:ablation}

\begin{table}[t]
  \centering
  \footnotesize
  \setlength{\tabcolsep}{2.2pt}
  \caption{\textbf{Ablation study}, AUROC (\%). Each row removes or replaces one element.
    $\Delta$: change of the mean (\textcolor{rbmute}{gray}: below 0.5).}
  \label{tab:ablation}
  \begin{tabular}{lcccrcr}
\toprule
& \multicolumn{4}{c}{MVTec LOCO AD} & \multicolumn{2}{c}{VID-AD} \\
\cmidrule(lr){2-5} \cmidrule(l){6-7}
& Logical & Struct. & Mean & \multicolumn{1}{c}{$\Delta$} & Mean & \multicolumn{1}{c}{$\Delta$} \\
\midrule
\rowcolor{rbblue!7}\textbf{Full method} & 99.3 & 95.9 & 97.6 &  & 96.1 &  \\
\midrule
\multicolumn{7}{l}{\emph{Rule kinds}} \\
w/o appearance rules & 99.2 & 82.0 & 90.6 & \textcolor{rbred}{$-7.0$} & 96.4 & \textcolor{rbmute}{$+0.3$} \\
w/o graph rules & 74.3 & 94.7 & 84.5 & \textcolor{rbred}{$-13.1$} & 75.1 & \textcolor{rbred}{$-21.0$} \\
\enspace 1 threshold per image & 71.5 & 93.1 & 82.3 & \textcolor{rbred}{$-15.3$} & 70.7 & \textcolor{rbred}{$-25.4$} \\
\midrule
\multicolumn{7}{l}{\emph{Score (ours: highest violation score)}} \\
average violation & 97.7 & 82.3 & 90.0 & \textcolor{rbred}{$-7.6$} & 95.3 & \textcolor{rbred}{$-0.8$} \\
share of violated rules & 98.5 & 93.7 & 96.1 & \textcolor{rbred}{$-1.5$} & 94.0 & \textcolor{rbred}{$-2.1$} \\
\midrule
\multicolumn{7}{l}{\emph{Rule learning}} \\
w/o relative color & 99.2 & 95.9 & 97.6 & \textcolor{rbmute}{$0.0$} & 94.8 & \textcolor{rbred}{$-1.3$} \\
w/o tolerance of \cref{eq:tolerance} & 99.6 & 94.7 & 97.2 & \textcolor{rbmute}{$-0.4$} & 89.0 & \textcolor{rbred}{$-7.1$} \\
w/o rule selection & 99.3 & 95.9 & 97.6 & \textcolor{rbmute}{$0.0$} & 96.7 & \textcolor{rbgreen}{$+0.6$} \\
\midrule
\multicolumn{7}{l}{\emph{Component counts}} \\
w/o training filter & 98.7 & 95.9 & 97.3 & \textcolor{rbmute}{$-0.3$} & 96.1 & \textcolor{rbmute}{$0.0$} \\
w/o counts & 99.0 & 95.9 & 97.5 & \textcolor{rbmute}{$-0.1$} & 96.0 & \textcolor{rbmute}{$-0.1$} \\
\enspace and prompt choice & 92.7 & 96.0 & 94.4 & \textcolor{rbred}{$-3.2$} & 89.9 & \textcolor{rbred}{$-6.2$} \\
\bottomrule
\end{tabular}

  \vspace{-8pt}
\end{table}

\paragraph{Rule kinds and scoring} \Cref{tab:ablation} shows that the two kinds of rules complement each other. Without graph
rules, the AUROC on logical anomalies of MVTec LOCO AD falls from 99.3\% to 74.3\%; without appearance rules, it falls from 95.9\% to
82.0\% on structural anomalies, while on VID-AD, which has only logical anomalies, they cost 0.3 points. One threshold per image instead
of a tolerance per component lowers the appearance rules alone by 2.2 and 4.4 points on MVTec LOCO AD and VID-AD, and averaging the
violations or using the share of violated rules lowers the mean by at least 1.5 and 0.8 points, as many satisfied rules mask a single
violated constraint.\looseness=-1

\paragraph{Rule learning and component counts} The tolerance of \cref{eq:tolerance} matters most with few images: on VID-AD, where rules are learned
from 40 images (80\% of 50), replacing it by the 99.5\% quantile of normal values, which ignores the number of rules and images, lowers
the mean by 7.1 points, against 0.4 points on MVTec LOCO AD. Rule selection serves
reliability rather than accuracy: the AUROC changes by at most 0.6 points without it, but the rule book would keep rules that fail on
held-out normal images. Without the optional counts, \ours{} still reaches 97.5\% on MVTec LOCO AD and 96.0\% on VID-AD,
again the highest among the compared methods; with a single fixed prompt per component, the AUROC drops to 94.4\% and 89.9\%, so prompt selection on normal images matters.\looseness=-1

\section{Limitations and Conclusion}
\label{sec:conclusion}

\paragraph{Limitations} The rules depend on the component maps: a wrong training map can widen a tolerance, and components that
cannot be named or segmented are out of reach. The fixed attributes do not suit every component, and sentences state the measurement,
not its cause: the cereals in \cref{fig:architecture} are called too low because filling more of their compartment lowers their
centroid. Blur and purely structural defects remain difficult. The decision threshold of 1 follows from $\alpha$ and is not fitted, so it does not adapt to few training images: with the 40 images of a VID-AD task, many normal images exceed it, although the AUROC remains 96.1\%.\looseness=-1

\paragraph{Conclusion} We proposed \ours{}, which learns a readable rule book from normal images and detects an anomaly through the rules that it violates. With accurate component maps, simple rules detect and explain what is
wrong without an opaque model; better segmentation is thus a promising direction.\looseness=-1

{
    \small
    \bibliographystyle{ieeenat_fullname}
    \bibliography{refs}
}
\clearpage
\appendix
\raggedbottom
\setcounter{figure}{0}\setcounter{table}{0}\setcounter{equation}{0}
\renewcommand{\thefigure}{S\arabic{figure}}\renewcommand{\thetable}{S\arabic{table}}
\renewcommand{\theequation}{S\arabic{equation}}
\renewcommand{\theHfigure}{S\arabic{figure}}\renewcommand{\theHtable}{S\arabic{table}}
\renewcommand{\theHequation}{S\arabic{equation}}\renewcommand{\theHsection}{S\Alph{section}}
\renewcommand{\dblfloatpagefraction}{0.8}
\twocolumn[{\centering\Large\textbf{Supplementary Material}\\[1.2em]
\normalsize{\centering
  \footnotesize
  \setlength{\tabcolsep}{4pt}
  \renewcommand{\arraystretch}{1.12}
  \captionof{table}{\textbf{Graph attributes}, grouped by rule family. $c$: a component or joint node with instances $Z\in\mathcal{Z}_c$, mask
    $M_c$, centroid $\bar{p}_c$ and bounding box $b_c=[b_c^{\min},b_c^{\max}]$ of all its instances; $|\cdot|$: area;
    $\lambda_Z$: largest eigenvalue of the pixel covariance of $Z$; $\oplus B_\delta$: dilation by a disk of radius $\delta$, which is 0.1
    times the typical size of the smaller of the two components; $\oslash$: element-wise division.}
  \label{tab:attributes}
  \begin{tabular}{@{}llp{0.75\textwidth}@{}}
    \toprule
    Family & Attribute & Definition \\
    \midrule
    count       & count           & number of instances $|\mathcal{Z}_c|$ \\
    \midrule
    size        & area            & $|M_c|$ \\
                & instance area   & $\min_Z|Z|$ and $\max_Z|Z|$ \\
                & size ratio      & $\min_Z|Z|\,/\max_Z|Z|$, for a component that usually has several instances \\
                & extent          & width and height of $b_c$ \\
    \midrule
    length      & instance length & $\min_Z\ell_Z$ and $\max_Z\ell_Z$, where $\ell_Z$ is $4\sqrt{\lambda_Z}$ (the major axis of the ellipse with the same second moments) or the extent of $Z$ along its main
                                    axis (0.5\% to 99.5\% quantile), whichever varies less over the normal images \\
                & length ratio    & $\min_Z\ell_Z/\max_Z\ell_Z$, for a component that usually has several instances \\
    \midrule
    orientation & orientation     & $(\cos 2\phi,\,\sin 2\phi)$, where $\phi$ is the direction of the main axis of the largest instance \\
    \midrule
    continuity  & pieces          & largest number of separate pieces of one instance, for a component whose count is the same in 90\% of the normal images \\
    \midrule
    occupancy   & holes           & number of holes in $M_c$, and the smallest and largest hole area \\
                & per compartment & for a container $c'$ (the same number of at least two holes in most normal images): smallest and largest number of instances
                                    of $c$ whose centroid lies in a hole, and their difference to the expected number (hole area over the typical
                                    hole area) \\
    \midrule
    position    & position        & $(\bar{p}_c-b_{c'}^{\min})\oslash(b_{c'}^{\max}-b_{c'}^{\min})$, for every component $c'$ that is larger
                                    than $c$ \\
    \midrule
    offset      & offset          & $\bar{p}_{c'}-\bar{p}_c$, for every pair of nodes \\
                & contact spread  & range of the contact places over the instances that $c$ touches \\
    \midrule
    contact     & touched         & $\#\{Z\in\mathcal{Z}_{c'}:|(M_c\oplus B_\delta)\cap Z|\geq\delta^2\}$, for a pair $(c,c')$ that touches in
                                    90\% of the normal images \\
                & contact place   & mean position of the contact inside the box of each touched instance \\
                & slot difference & if the touched instances sit in a row on several holders (the levers of a connector): range over the
                                    holders of the rank of the touched instance in its row \\
    \midrule
    color       & color           & mean CIELAB color of $M_c$, corrected by the change of the other components' mean color from its normal
                                    value \\
    \midrule
    co-occurrence & combination   & pair of categorical attributes whose normalized mutual information is at least 0.3 \\
    \midrule
    appearance  & appearance      & violation $v^{\mathrm{app}}_c$ of \cref{eq:appearance} \\
    \bottomrule
  \end{tabular}
\vspace{1.2em}}
}]
\section{Graph Attributes}
\label{sec:supp_attributes}

\Cref{tab:attributes} defines the attributes of the knowledge graph (\cref{sec:graph}), grouped into the rule families of the ablation
study and \cref{fig:faults}. Joint nodes have the same attributes as single components. Areas and lengths are measured in the relative
units of \cref{eq:units}, offsets in units of the most stable component, positions as fractions of a bounding box, and contact places as
fractions of the box of the touched instance. Instances and holes smaller than $\eta=0.2$ times the typical instance
(the area-weighted median over the normal images) are ignored. Categorical attributes do not form rules on their own: the type of
a joint node, the word read by TrOCR~\cite{li2023trocr}, the color cluster of a component and the group of a multimodal size define the
separate groups of the conditional rules and form the co-occurrence rules.

\paragraph{Rule details} A co-occurrence rule allows a combination of two categorical attributes if it occurs at least twice and in at
least 1\% of the normal images. During rule selection (\cref{sec:rules}), a rule that is not learned from $\mathcal{D}\setminus\mathcal{D}_{s,f}$ counts as violated by every image of the held-out fold $\mathcal{D}_{s,f}$. A normal count may also require only that a component is present, as for the cereals of the breakfast box.

\section{Rule Families by Anomaly Type}
\label{sec:supp_families}

\begin{figure*}[t]
  \centering
  \includegraphics{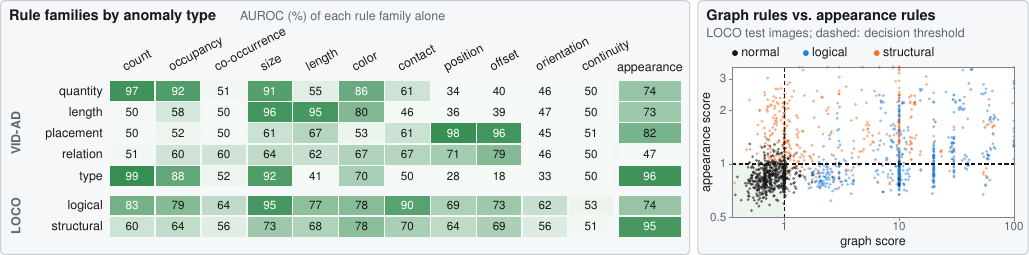}
  \caption{\textbf{Which rules detect which anomalies.} Left: AUROC of the highest violation score within one rule family, for each anomaly
    type against the normal images. At 50, a family does not respond to this type; below 50, its violations are lower on these anomalies
    than on normal images, for example because the component is missing and its rules cannot be violated. The mixed anomalies of VID-AD
    are omitted. Right: graph score and appearance score of every test image of MVTec LOCO AD.}
  \label{fig:faults}
\end{figure*}

Each rule family responds to the faults that its name suggests (\cref{fig:faults}, left): count rules detect wrong quantities and types
(97 and 99\%), length and size rules detect wrong lengths, and position and offset rules detect wrong placements. Wrong relations between
components are the most difficult type on VID-AD, where the best single family reaches 79\% and the complete rule book 92.1\%. On MVTec
LOCO AD (\cref{fig:faults}, right), most logical anomalies have a high graph score, and most structural anomalies have a high appearance
score.

\begin{table}[t]
  \centering
  \footnotesize
  \setlength{\tabcolsep}{2.6pt}
  \caption{\textbf{Every rule family removed in turn}, and the learning choices left out of \cref{tab:ablation}, image-level AUROC (\%).
    $\Delta$: change of the mean.}
  \label{tab:supp_allfamilies}
  \begin{tabular}{lcccrcr}
    \toprule
    & \multicolumn{4}{c}{MVTec LOCO AD} & \multicolumn{2}{c}{VID-AD} \\
    \cmidrule(lr){2-5} \cmidrule(l){6-7}
    & Logical & Struct. & Mean & \multicolumn{1}{c}{$\Delta$} & Mean & \multicolumn{1}{c}{$\Delta$} \\
    \midrule
    Full method & 99.3 & 95.9 & 97.6 & & 96.1 & \\
    \midrule
    w/o count rules & 99.3 & 95.9 & 97.6 & $0.0$ & 96.1 & $0.0$ \\
    w/o size rules & 97.2 & 95.5 & 96.4 & $-1.2$ & 96.2 & $+0.1$ \\
    w/o length rules & 99.3 & 95.7 & 97.5 & $-0.1$ & 96.1 & $0.0$ \\
    w/o orientation rules & 99.2 & 95.9 & 97.6 & $0.0$ & 96.1 & $0.0$ \\
    w/o position rules & 98.9 & 95.9 & 97.4 & $-0.2$ & 96.0 & $-0.1$ \\
    w/o occupancy rules & 98.6 & 96.0 & 97.3 & $-0.3$ & 96.8 & $+0.7$ \\
    w/o offset rules & 99.3 & 96.0 & 97.7 & $+0.1$ & 96.1 & $0.0$ \\
    w/o contact rules & 97.5 & 96.2 & 96.9 & $-0.7$ & 96.1 & $0.0$ \\
    w/o continuity rules & 99.3 & 95.9 & 97.6 & $0.0$ & 96.1 & $0.0$ \\
    w/o color rules & 97.8 & 93.8 & 95.8 & $-1.8$ & 92.8 & $-3.3$ \\    w/o co-occurrence rules & 99.3 & 96.0 & 97.6 & $0.0$ & 93.9 & $-2.2$ \\
    \midrule
    w/o text attribute & 99.3 & 95.9 & 97.6 & $0.0$ & 93.9 & $-2.2$ \\
    w/o relative sizes & 99.5 & 95.8 & 97.7 & $+0.1$ & 95.9 & $-0.2$ \\
    w/o joint nodes & 99.2 & 95.9 & 97.6 & $0.0$ & 96.1 & $0.0$ \\
    \bottomrule
  \end{tabular}
\end{table}

\paragraph{Removing each family} \Cref{tab:supp_allfamilies} removes each rule family in turn. The families that describe counts, lengths,
orientations, positions, offsets and the number of pieces of an instance (continuity) change either mean by at most 0.2 points. Relative sizes and joint nodes change the AUROC by at most 0.2 points. A missing
or extra component changes many attributes at once, such as areas, offsets and contacts, so it violates rules of several families, and
removing one of them rarely hides it.

\section{Results per Category}
\label{sec:supp_perclass}

\Cref{tab:supp_loco,tab:supp_vidad,tab:supp_structural} report the image-level AUROC of \ours{} per category and scene,
averaged over the five seeds of the rule selection. On MVTec LOCO AD, the graph rules detect the logical anomalies of every category with
at least 98.3\%, whereas the appearance rules detect most structural anomalies, except for the pushpins, for which the graph rules perform
better. On VID-AD, blur and the cable background are the most difficult conditions, and half of the remaining error comes from three of the
50 tasks: the ropes on the cable background, and the cookies and the stationery under blur.

\begin{table}[t]
  \centering
  \footnotesize
  \setlength{\tabcolsep}{3pt}
  \caption{\textbf{MVTec LOCO AD per category}, image-level AUROC (\%) of the graph rules only, the appearance rules only and the full method,
    and the number of rules in the rule book.}
  \label{tab:supp_loco}
  \resizebox{\linewidth}{!}{\begin{tabular}{@{}lccc@{\hspace{10pt}}ccc@{\hspace{10pt}}cc@{}}
\toprule
& \multicolumn{3}{c@{\hspace{10pt}}}{Logical} & \multicolumn{3}{c@{\hspace{10pt}}}{Structural} & & \\
\cmidrule(r{10pt}){2-4} \cmidrule(r{10pt}){5-7}
Category & Graph & Appear. & Full & Graph & Appear. & Full & Mean & Rules \\
\midrule
Breakfast box & 99.8 & 86.8 & 99.7 & 59.9 & 96.2 & 93.1 & 96.4 & 305 \\
Juice bottle & 99.6 & 91.5 & 99.6 & 88.2 & 97.0 & 97.8 & 98.7 & 283 \\
Pushpins & 99.7 & 59.5 & 99.7 & 94.2 & 87.8 & 95.6 & 97.6 & 79 \\
Screw bag & 98.3 & 53.7 & 98.0 & 82.7 & 95.9 & 97.1 & 97.6 & 123 \\
Splicing connectors & 98.7 & 80.1 & 99.4 & 85.0 & 96.4 & 95.9 & 97.7 & 135 \\
\midrule
\textbf{Mean} & 99.2 & 74.3 & 99.3 & 82.0 & 94.7 & 95.9 & \textbf{97.6} & 185 \\
\bottomrule
\end{tabular}
}
\end{table}

\begin{table}[t]
  \centering
  \footnotesize
  \setlength{\tabcolsep}{4.5pt}
  \caption{\textbf{VID-AD per scene and condition}, image-level AUROC (\%) of the full method.}
  \label{tab:supp_vidad}
  \begin{tabular}{@{}lcccccc@{}}
\toprule
Scene & White & Cable & Mesh & Low light & Blur & Mean \\
\midrule
Balls & 100.0 & 99.4 & 95.4 & 96.0 & 82.8 & 94.7 \\
Blocks & 100.0 & 100.0 & 100.0 & 100.0 & 96.2 & 99.2 \\
Cookies & 95.9 & 96.3 & 100.0 & 92.9 & 69.5 & 90.9 \\
Dishes & 100.0 & 97.7 & 99.8 & 100.0 & 98.5 & 99.2 \\
Fruits & 100.0 & 99.7 & 100.0 & 100.0 & 100.0 & 99.9 \\
Ropes & 97.0 & 60.6 & 94.7 & 97.0 & 92.6 & 88.4 \\
Stationery & 99.7 & 92.9 & 100.0 & 95.7 & 73.3 & 92.3 \\
Sticks & 100.0 & 100.0 & 100.0 & 100.0 & 100.0 & 100.0 \\
Tapes & 100.0 & 99.3 & 100.0 & 99.2 & 100.0 & 99.7 \\
Tools & 98.6 & 96.5 & 97.2 & 96.8 & 93.9 & 96.6 \\
\midrule
\textbf{Mean} & 99.1 & 94.2 & 98.7 & 97.8 & 90.7 & \textbf{96.1} \\
\bottomrule
\end{tabular}

\end{table}

\begin{table}[t]
  \centering
  \footnotesize
  \setlength{\tabcolsep}{4pt}
  \caption{\textbf{MVTec AD and VisA per category}, image-level AUROC (\%) of the appearance rules only and the full method.}
  \label{tab:supp_structural}
  \begin{tabular}{@{}lcc@{\hspace{14pt}}lcc@{}}
\toprule
\multicolumn{3}{@{}c@{\hspace{14pt}}}{MVTec AD} & \multicolumn{3}{c@{}}{VisA} \\
\cmidrule(r{14pt}){1-3} \cmidrule{4-6}
Category & Appear. & Full & Category & Appear. & Full \\
\midrule
Bottle & 100.0 & 100.0 & Candle & 96.5 & 97.4 \\
Cable & 99.8 & 98.5 & Capsules & 99.5 & 97.3 \\
Capsule & 98.0 & 97.3 & Cashew & 97.9 & 97.2 \\
Carpet & 99.5 & 99.5 & Chewinggum & 99.3 & 99.3 \\
Grid & 100.0 & 100.0 & Fryum & 98.9 & 98.7 \\
Hazelnut & 99.7 & 97.2 & Macaroni1 & 99.6 & 99.6 \\
Leather & 100.0 & 100.0 & Macaroni2 & 94.9 & 94.6 \\
Metal nut & 100.0 & 100.0 & Pcb1 & 97.4 & 96.8 \\
Pill & 98.9 & 98.9 & Pcb2 & 96.9 & 95.7 \\
Screw & 95.2 & 86.8 & Pcb3 & 96.7 & 90.6 \\
Tile & 98.8 & 100.0 & Pcb4 & 99.0 & 97.1 \\
Toothbrush & 90.8 & 85.1 & Pipe fryum & 96.3 & 95.2 \\
Transistor & 99.5 & 100.0 &  &  &  \\
Wood & 99.5 & 99.5 &  &  &  \\
Zipper & 100.0 & 100.0 &  &  &  \\
\midrule
\textbf{Mean} & 98.6 & \textbf{97.5} & \textbf{Mean} & 97.7 & \textbf{96.6} \\
\bottomrule
\end{tabular}

\end{table}

\begin{figure*}[t]
  \centering
  \includegraphics{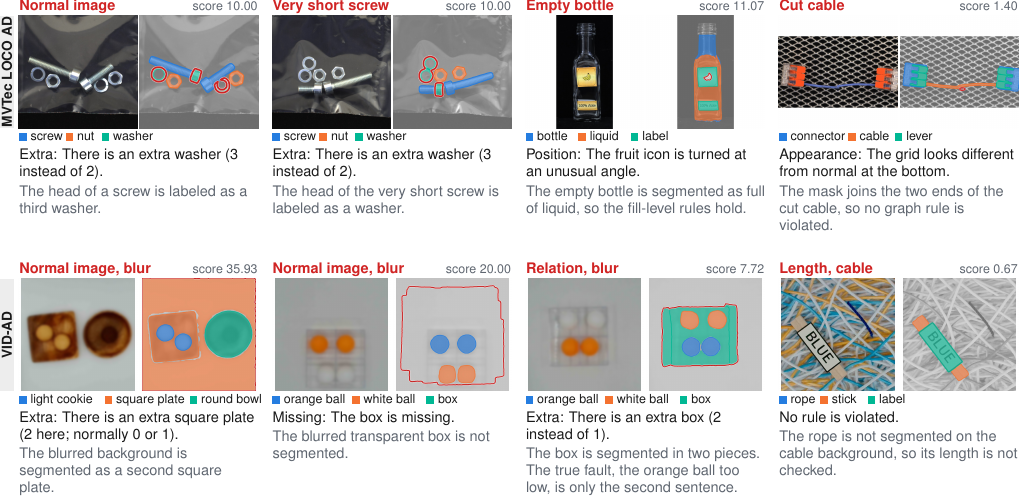}
  \caption{\textbf{Failures caused by the component masks.} Left: test image; right: the masks of the components in the legend, with the
    region of the first sentence outlined in red. Black: the first sentence of the explanation; gray: the cause, identified by inspecting
    the masks. A score above 1 indicates an anomaly, so the normal images are false positives and the last anomaly is missed.}
  \label{fig:supp_segmentation}
\end{figure*}

\section{Failures Caused by the Component Masks}
\label{sec:supp_failures}

The rules are only as reliable as the component maps, and a wrong mask can cause both false positives and missed anomalies
(\cref{fig:supp_segmentation}). On MVTec LOCO AD, a mask that labels part of a screw as a washer adds an instance, and a mask that misses a
change of state, such as an empty bottle or a cut cable, hides the fault. On VID-AD, blur and the cable background remove, split or add
whole components: the blurred box of the balls is missed or split in two, the blurred background of the cookies becomes a second plate, and
the rope on the cable background is not detected. These tasks are among the most difficult in \cref{tab:supp_vidad}.

\begin{figure*}[p]
  \centering
  \includegraphics{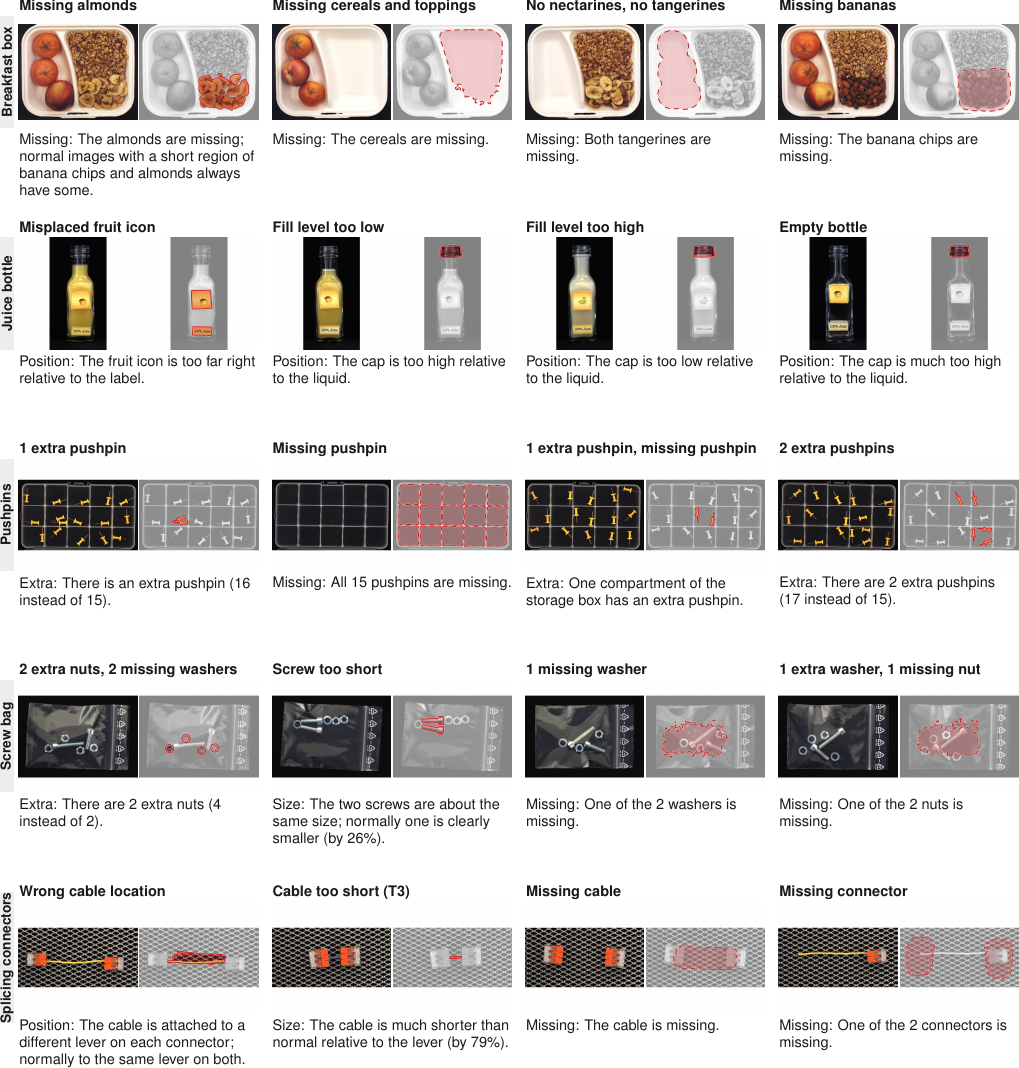}
  \caption{\textbf{More explanations on MVTec LOCO AD}: four logical anomalies of different types per category, drawn at random among the
    detected anomalies whose first sentence identifies the anomalous component. Left: test image; right: the fault of the first sentence on the
    image (dashed: where a missing component belongs).}
  \label{fig:supp_loco}
\end{figure*}

\begin{figure*}[p]
  \centering
  \includegraphics{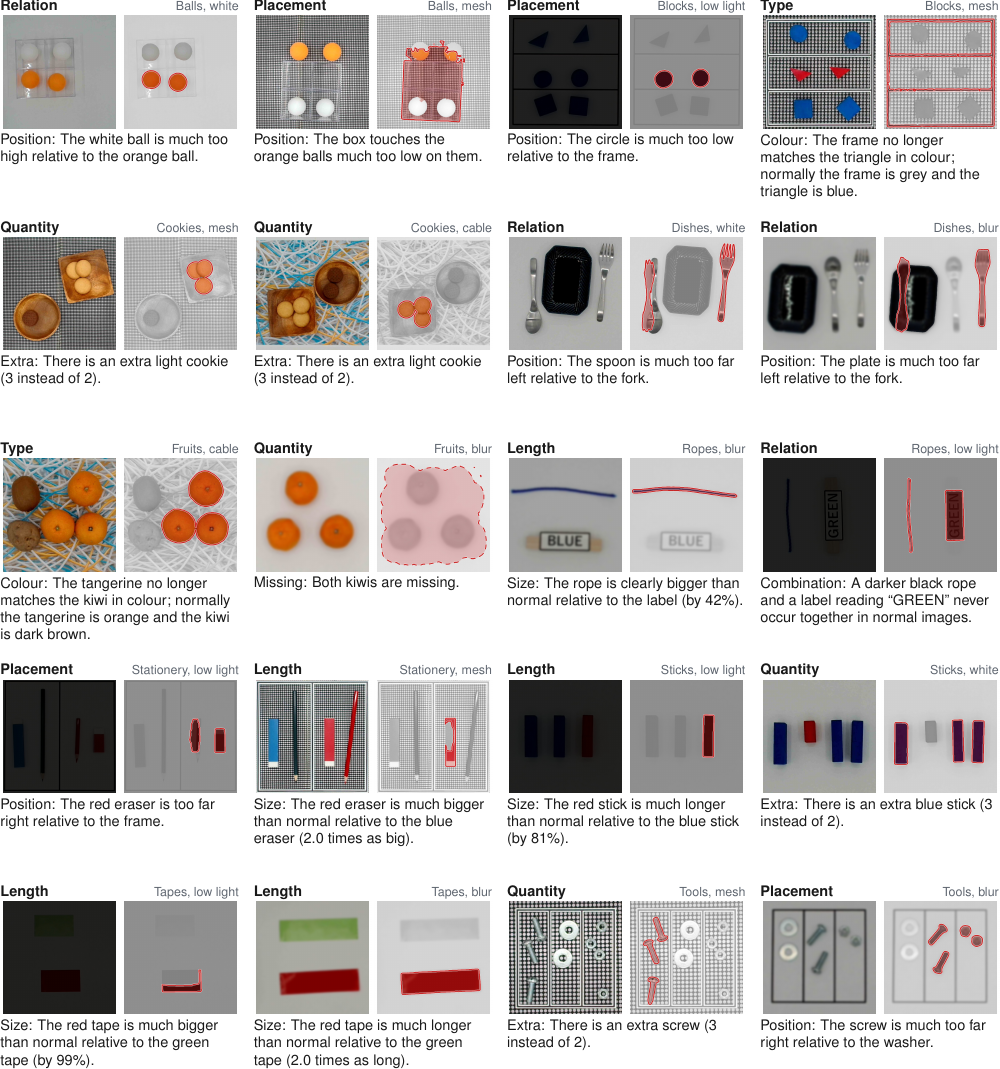}
  \caption{\textbf{More explanations on VID-AD}: two anomalies per scene under different conditions, drawn at random among the detected
    anomalies whose first sentence names the type of the anomaly. Heading: anomaly type (left) and scene and condition (right).}
  \label{fig:supp_vidad}
\end{figure*}

\begin{figure*}[t]
  \centering
  \includegraphics{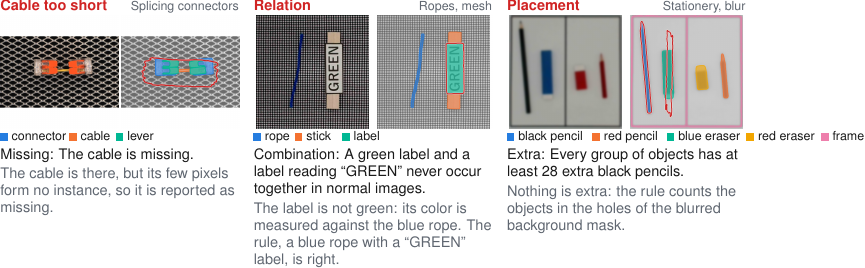}
  \caption{\textbf{Wrong explanations} among the drawn images of \cref{fig:supp_loco,fig:supp_vidad}. Left: test image; right: the masks of
    the components in the legend, with the region of the first sentence outlined in red. Black: the first sentence; gray: the reason it is
    wrong.}
  \label{fig:supp_wrong}
\end{figure*}

\begin{table*}[t]
  \centering
  \scriptsize
  \setlength{\tabcolsep}{4pt}
  \caption{\textbf{Components counted as anomalous} for each logical defect type of MVTec LOCO AD, used only to evaluate the explanations
    (\cref{sec:explanations}). Images: logical anomalies of the test set.}
  \label{tab:expected}
  \begin{tabular}{@{}p{.62\textwidth}p{.28\textwidth}r@{}}
    \toprule
    Defect types & Anomalous components & Images \\
    \midrule
    \multicolumn{3}{@{}l}{\textit{Breakfast box} (components: tangerine, nectarine, cereals, banana chips, almonds, lunch box)}\\
    \raggedright \texttt{missing\_\allowbreak{}cereals} & cereals & 8 \tabularnewline
    \raggedright \texttt{missing\_\allowbreak{}bananas} & banana chips & 11 \tabularnewline
    \raggedright \texttt{missing\_\allowbreak{}almonds} & almonds & 11 \tabularnewline
    \raggedright \texttt{0\_\allowbreak{}nectarines\_\allowbreak{}0\_\allowbreak{}tangerines}, \texttt{0\_\allowbreak{}nectarines\_\allowbreak{}1\_\allowbreak{}tangerine}, \texttt{0\_\allowbreak{}nectarines\_\allowbreak{}2\_\allowbreak{}tangerines}, \texttt{0\_\allowbreak{}nectarines\_\allowbreak{}3\_\allowbreak{}tangerines}, \texttt{0\_\allowbreak{}nectarines\_\allowbreak{}4\_\allowbreak{}tangerines}, \texttt{1\_\allowbreak{}nectarine\_\allowbreak{}1\_\allowbreak{}tangerine}, \texttt{2\_\allowbreak{}nectarines\_\allowbreak{}1\_\allowbreak{}tangerine}, \texttt{3\_\allowbreak{}nectarines\_\allowbreak{}0\_\allowbreak{}tangerines} & tangerine, nectarine & 19 \tabularnewline
    \raggedright \texttt{missing\_\allowbreak{}toppings} & banana chips, almonds & 7 \tabularnewline
    \raggedright \texttt{missing\_\allowbreak{}cereals\_\allowbreak{}and\_\allowbreak{}toppings}, \texttt{overflow}, \texttt{underflow}, \texttt{wrong\_\allowbreak{}ratio} & cereals, banana chips, almonds & 24 \tabularnewline
    \raggedright \texttt{compartments\_\allowbreak{}swapped} & tangerine, nectarine, cereals, banana chips, almonds & 3 \tabularnewline
    \midrule
    \multicolumn{3}{@{}l}{\textit{Juice bottle} (components: bottle, cap, label, fruit icon, liquid)}\\
    \raggedright \texttt{misplaced\_\allowbreak{}label\_\allowbreak{}bottom}, \texttt{misplaced\_\allowbreak{}label\_\allowbreak{}top}, \texttt{missing\_\allowbreak{}bottom\_\allowbreak{}label} & label & 21 \tabularnewline
    \raggedright \texttt{misplaced\_\allowbreak{}fruit\_\allowbreak{}icon}, \texttt{missing\_\allowbreak{}fruit\_\allowbreak{}icon} & fruit icon & 15 \tabularnewline
    \raggedright \texttt{empty\_\allowbreak{}bottle}, \texttt{wrong\_\allowbreak{}fill\_\allowbreak{}level\_\allowbreak{}not\_\allowbreak{}enough}, \texttt{wrong\_\allowbreak{}fill\_\allowbreak{}level\_\allowbreak{}too\_\allowbreak{}much} & liquid & 48 \tabularnewline
    \raggedright \texttt{missing\_\allowbreak{}bottom\_\allowbreak{}label+\allowbreak{}missing\_\allowbreak{}top\_\allowbreak{}label}, \texttt{missing\_\allowbreak{}top\_\allowbreak{}label}, \texttt{swapped\_\allowbreak{}labels} & label, fruit icon & 36 \tabularnewline
    \raggedright \texttt{wrong\_\allowbreak{}juice\_\allowbreak{}type} & fruit icon, liquid & 22 \tabularnewline
    \midrule
    \multicolumn{3}{@{}l}{\textit{Pushpins} (components: pushpin, compartment, storage box)}\\
    \raggedright \texttt{1\_\allowbreak{}additional\_\allowbreak{}pushpin}, \texttt{1\_\allowbreak{}additional\_\allowbreak{}pushpin+\allowbreak{}missing\_\allowbreak{}pushpin}, \texttt{2\_\allowbreak{}additional\_\allowbreak{}pushpins}, \texttt{missing\_\allowbreak{}pushpin} & pushpin & 78 \tabularnewline
    \raggedright \texttt{missing\_\allowbreak{}separator} & compartment & 13 \tabularnewline
    \midrule
    \multicolumn{3}{@{}l}{\textit{Screw bag} (components: screw, nut, washer, bag)}\\
    \raggedright \texttt{1\_\allowbreak{}additional\_\allowbreak{}long\_\allowbreak{}screw}, \texttt{1\_\allowbreak{}additional\_\allowbreak{}short\_\allowbreak{}screw}, \texttt{1\_\allowbreak{}missing\_\allowbreak{}long\_\allowbreak{}screw}, \texttt{1\_\allowbreak{}missing\_\allowbreak{}short\_\allowbreak{}screw}, \texttt{1\_\allowbreak{}very\_\allowbreak{}short\_\allowbreak{}screw}, \texttt{2\_\allowbreak{}very\_\allowbreak{}short\_\allowbreak{}screws}, \texttt{screw\_\allowbreak{}too\_\allowbreak{}long}, \texttt{screw\_\allowbreak{}too\_\allowbreak{}short} & screw & 89 \tabularnewline
    \raggedright \texttt{1\_\allowbreak{}additional\_\allowbreak{}nut}, \texttt{1\_\allowbreak{}missing\_\allowbreak{}nut} & nut & 12 \tabularnewline
    \raggedright \texttt{1\_\allowbreak{}additional\_\allowbreak{}washer}, \texttt{1\_\allowbreak{}missing\_\allowbreak{}washer} & washer & 12 \tabularnewline
    \raggedright \texttt{1\_\allowbreak{}additional\_\allowbreak{}nut+\allowbreak{}1\_\allowbreak{}missing\_\allowbreak{}washer}, \texttt{1\_\allowbreak{}additional\_\allowbreak{}washer+\allowbreak{}1\_\allowbreak{}missing\_\allowbreak{}nut}, \texttt{2\_\allowbreak{}additional\_\allowbreak{}nuts+\allowbreak{}2\_\allowbreak{}missing\_\allowbreak{}washers}, \texttt{2\_\allowbreak{}additional\_\allowbreak{}washers+\allowbreak{}2\_\allowbreak{}missing\_\allowbreak{}nuts} & nut, washer & 24 \tabularnewline
    \midrule
    \multicolumn{3}{@{}l}{\textit{Splicing connectors} (components: connector, cable, grid, lever)}\\
    \raggedright \texttt{missing\_\allowbreak{}connector}, \texttt{wrong\_\allowbreak{}connector\_\allowbreak{}type\_\allowbreak{}3\_\allowbreak{}2}, \texttt{wrong\_\allowbreak{}connector\_\allowbreak{}type\_\allowbreak{}5\_\allowbreak{}2}, \texttt{wrong\_\allowbreak{}connector\_\allowbreak{}type\_\allowbreak{}5\_\allowbreak{}3} & connector & 21 \tabularnewline
    \raggedright \texttt{cable\_\allowbreak{}color}, \texttt{cable\_\allowbreak{}cut}, \texttt{cable\_\allowbreak{}too\_\allowbreak{}short\_\allowbreak{}T2}, \texttt{cable\_\allowbreak{}too\_\allowbreak{}short\_\allowbreak{}T3}, \texttt{cable\_\allowbreak{}too\_\allowbreak{}short\_\allowbreak{}T5}, \texttt{extra\_\allowbreak{}cable}, \texttt{missing\_\allowbreak{}cable}, \texttt{wrong\_\allowbreak{}cable\_\allowbreak{}location} & cable & 85 \tabularnewline
    \raggedright \texttt{missing\_\allowbreak{}connector\_\allowbreak{}and\_\allowbreak{}cable} & connector, cable & 2 \tabularnewline
    \bottomrule
  \end{tabular}
\end{table*}

\section{Sentence Selection}
\label{sec:supp_sentences}

Every violated graph rule becomes a sentence with a fault type (missing, extra, broken, color, size, position, connection, shape or
combination), which depends on the rule family and on the side of the normal range that the value leaves, and the sentence names the
components on which the rule is measured. Colors and sizes are relative, so a color sentence also states which components no
longer match and their normal colors, and a size sentence names the reference component. The reported sentences are selected from these two properties alone by the fixed steps below,
which involve neither learning nor test images; \cref{fig:explain} illustrates them for one image.

\paragraph{Order} Counts and components that are missing or added come first, then the amount of a component that is partly missing, then
a side of a component that moved inward because part of it is missing, and then the other faults in decreasing order of violation. Changes
of shape and unusual combinations are reported only if no other fault type is reported, because they usually accompany another fault.

\paragraph{What follows from a missing or added component} A violation is omitted if it follows from a reported fault. This applies to all
other violations of a component that is missing entirely; to the amount and the counts per compartment of a component whose total count is
reported; to the size, position, shape, contacts and combinations of a component whose count or amount is reported; and to the size,
position, shape and color of the component on or in which such a component lies, that is, a large component such as a box, bag or grid, the
background, or the enclosing component. The counts per compartment of a container are also omitted if a component inside it is missing,
because its compartments then change. A component with less than half of its normal area is reported as mostly missing instead of its size,
position, shape, contacts or color; if at least 5\% of it remains and the remainder is smaller or shorter than normal, that size is reported
instead, and no other fault of the component.

\paragraph{Changed references} Sizes, offsets and colors are measured relative to other components (\cref{sec:graph}), so a violation is
also omitted if its reference is abnormal in the image: a size measured against a component that is absent or has the wrong count, a
smaller size measured against a box, bag or grid whose visible area is larger than normal, an offset from an absent component, and every
color if a component is missing, mostly missing or added. If these checks leave no sentence, the sentences are selected without them, so
every anomalous image receives an explanation.

\paragraph{Repetition} Each component is described once per fault type: a sentence is skipped if an earlier sentence of the same type names
the same components, a subset or a superset of them, so a joint node is reported only if none of its components has the same fault. A
displacement is reported once even if several components show it, and if two rules give the same number for the same component, such as
the count of the nuts and the number of nuts that touch the bag, only the first is reported. Counts per compartment are reported separately
from total counts, because they indicate the location of the fault. At most three sentences describe the graph rules; if an appearance rule
is violated, one more sentence names the component with the largest appearance violation and its location, and this sentence comes first
if its violation exceeds that of the graph rules.

\section{Additional Explanations}
\label{sec:supp_qualitative}

The explanations in \cref{fig:supp_loco,fig:supp_vidad} are not selected by hand. For each category of MVTec LOCO AD, four logical anomalies
of different types are drawn, and for each scene of VID-AD, two anomalies under different conditions, at random with a fixed seed among the
detected anomalies whose first sentence identifies the anomalous component (MVTec LOCO AD) or the type of the anomaly (VID-AD, with the assignment
of rule families to types of \cref{tab:types}). Within an explanation, counts and missing amounts are reported first and the other
faults in decreasing order of violation. We checked each drawn first sentence against a normal image, the masks and the attributes; wrong
ones are shown in \cref{sec:supp_wrong} and replaced by another draw that passes the same selection. A first sentence that passes
this check can still describe the fault indirectly, for example an empty bottle as a cap that is too high relative to the liquid, and the
outlined region follows the masks, so its boundary can be imprecise.

\section{Wrong Explanations}
\label{sec:supp_wrong}

Of the 40 explanations drawn for \cref{fig:supp_loco,fig:supp_vidad}, three have a wrong first sentence (\cref{fig:supp_wrong}),
although each identifies the anomalous component or the type of the anomaly. Two of them originate from the masks. A cable too short to form an
instance is reported as missing, and on a blurred image of the stationery, a rule that counts the objects in the holes of the background
mask reports extra objects that are not present. Such rules give the first sentence for 210 of the 5,373 detected anomalies of VID-AD
(3.9\%), mostly for the stationery under blur and for the ropes; the counts per compartment fail in the same way for the stationery on the
cable background, so its replacement comes from another condition. The third error concerns the wording: the colors of a component are
measured relative to the other components, and the rule book names its color types by these relative colors, so a beige label next to a
blue rope is called green, although the violated rule, a blue rope with a label reading ``GREEN'', is the actual fault. The type check on
VID-AD (\cref{sec:supp_types}) counts the last two as correct, because it compares only the rule family with the anomaly type.

\begin{table*}[t]
  \centering
  \footnotesize
  \setlength{\tabcolsep}{4pt}
  \caption{\textbf{Constants of \ours{}}, the same for every dataset and category. Besides the significance level $\alpha$, $\eta$ and $\rho$ are the two
    constants of the method. The others are fixed defaults of the implementation.}
  \label{tab:allconstants}
  \begin{tabular}{@{}llp{0.65\textwidth}@{}}
    \toprule
    Constant & Value & Role and reason \\
    \midrule
    significance level $\alpha$ & 0.05 & divided among the $R$ graph rules and the $K$
      appearance rules by the Bonferroni correction; sets every normal range and the largest violation rate of a kept rule \\
    fragment fraction $\eta$ & 0.2 & instances and holes smaller than $\eta$ times the typical instance are mask fragments \\
    presence share $\rho$ & 0.9 & a structural fact (a contact, a component inside another, a word on a component, a color, a fixed count for the
      piece rules) enters the graph or the rule book only if it holds on this share of the normal images \\
    \midrule
    tolerance $k$ & $t$ or $\chi$ quantile & prediction interval for one new value from $n$ values; $\chi$ for the Mahalanobis
      distance \\
    minimum number of images $n_{\min}$ & 100 & images with normal counts, topped up by those with the fewest wrong counts, so that every range is
      estimated from enough images \\
    candidate share & 50\% & an attribute absent from most images cannot be estimated \\
    robust scale & $1.4826\cdot$MAD & median absolute deviation (MAD), scaled to the standard deviation of Gaussian data \\
    deviation floor $\varepsilon$ & 2\% & $\sigma\geq\varepsilon\,|m|$, as a measurement on a component map is not finer \\
    constant rule & $10\,|x-m|$ & one unit of deviation from a value shared by all normal images gives 10, far above 1, so these
      certain faults rank before borderline violations of other rules \\
    co-occurrence & 3; NMI $\geq 0.3$ & violation of an unseen combination, above 1 but below a constant-rule fault; a combination is allowed if seen at least twice and in 1\% of the normal
      images; dependence: normalized mutual information (NMI) $\geq0.3$ \\
    integer range & central 99.5\% & a range from $\sigma$ is not meaningful for a few integer values \\
    size groups & 1 to 3 & Bayesian information criterion; kept if the silhouette is at least 0.6 (separate groups) \\
    color clusters & 1 to 4 & Bayesian information criterion; at most four, such as the three cable colors \\
    joint node & $r<-0.5$ & large negative correlation~\cite{cohen1988power} of the areas of two components seen in ${\geq}95\%$ of the images \\
    cross-validation splits $S$ & 5 & $5\times2$ cross-validation~\cite{dietterich1998tests}, five two-fold splits used in both directions \\
    \midrule
    image size & 448 px & $32\times32$ patches of DINOv2 ViT-B/14; layers 8, 10 and 12, class token subtracted \\
    memory bank & 10\% & greedy coreset of the normal patches, as in PatchCore \\
    patch owner & 25\% & a patch belongs to the smallest component covering a quarter of it, so small components keep their border
      patches \\
    component score & top 3 & mean of the three largest patch distances, less sensitive to one noisy patch than the largest \\
    \bottomrule
  \end{tabular}
\end{table*}

\section{Explanation Evaluation on MVTec LOCO AD}
\label{sec:supp_expected}

MVTec LOCO AD labels each test anomaly with a defect type, but not with the components involved. To evaluate the explanations
(\cref{sec:explanations}), we map each logical defect type to its anomalous components (\cref{tab:expected}); the method itself never
uses this mapping. A rule names a component if the component occurs in the rule, so a rule on a joint node or on a relation names all the
components involved. The graph rule with the highest violation score identifies the anomalous component if it names at least one of them. The reported share is
computed over the logical anomalies that violate at least one graph rule, 99\% of them, separately for each category, and averaged over the
five categories and the five seeds of the rule selection.

The graph rule with the highest violation score identifies the anomalous component in 85.8\% of these images. As one fault also changes the
offsets, contacts and relative sizes of other components, the highest violation does not always fall on a rule of the anomalous
component; among the three violated rules with the highest violation scores, one identifies it in 91.2\% of the images. For comparison,
the appearance rule with the highest violation score identifies the anomalous component in only 24.7\%. A missing component has no
patches, so its appearance rule cannot report it, and a wrong count, position or combination, such as the cable connected to a different
lever in \cref{fig:teaser}a, usually leaves every component looking normal. The component that looks most unusual is therefore rarely
the anomalous one, and the explanation must come from the graph rules.

\begin{table}[t]
  \centering
  \footnotesize
  \caption{\textbf{Sensitivity to $\eta$ and $\rho$}, image-level AUROC (\%), with all other constants unchanged.}
  \label{tab:sensitivity}
  \begin{tabular}{lcccc}
    \toprule
    & \multicolumn{3}{c}{MVTec LOCO AD} & VID-AD \\
    \cmidrule(lr){2-4}\cmidrule(lr){5-5}
    Setting & Logical & Struct. & Mean & Mean \\
    \midrule
    $\eta=0.2$, $\rho=0.9$ (used) & 99.3 & 95.9 & 97.6 & 96.1 \\
    $\eta=0.1$  & 99.0 & 95.9 & 97.4 & 95.9 \\
    $\eta=0.3$  & 99.7 & 96.2 & 97.9 & 94.9 \\
    $\rho=0.8$  & 99.3 & 95.9 & 97.6 & 96.2 \\
    $\rho=0.95$ & 99.3 & 96.0 & 97.6 & 94.9 \\
    \bottomrule
  \end{tabular}
\end{table}

\section{\texorpdfstring{Explanation Evaluation on VID-AD}{Explanation Evaluation on VID-AD}}
\label{sec:supp_types}

\begin{table}[t]
  \centering
  \footnotesize
  \setlength{\tabcolsep}{3pt}
  \caption{\textbf{Anomaly types of VID-AD and the rule families assigned to them.} Kind: the kind of constraint that the type violates
    in the protocol of EviRef~\cite{huang2026eviref} (O: occupancy, S: semantics, R: relation). Agreement (\%): share of the anomalous images
    of a type whose rule with the highest violation score belongs to a family of the correct kind, on the 45 tasks without the ropes, averaged over five seeds.}
  \label{tab:types}
  \begin{tabular}{@{}llp{.36\columnwidth}rr@{}}
    \toprule
    Type & Kind & Rule families & Images & Agreement \\
    \midrule
    Quantity  & O & count, continuity                  & 990   & 83.5 \\
    Length    & O & size, length                       & 740   & 91.4 \\
    Type      & S & color, appearance                  & 970   & 3.6 \\
    Placement & R & position, occupancy, contact       & 990   & 97.3 \\
    Relation  & R & offset, orientation, co-occurrence & 730   & 91.5 \\
    \midrule
    All       &   &                                    & 4,420 & 71.7 \\
    \bottomrule
  \end{tabular}
\end{table}

VID-AD labels each logical anomaly with a type: quantity, length, type, placement, relation, or a mix of several. It provides neither
masks nor component names, so the anomalous component cannot be checked as on MVTec LOCO AD (\cref{sec:supp_expected}). Instead, we check
whether the explanation names the right kind of constraint, following EviRef~\cite{huang2026eviref}. EviRef scores three kinds of
constraints with separate paths, occupancy (quantity and length anomalies), semantics (type anomalies) and relations (placement and
relation anomalies), takes the path with the largest score as its answer, and evaluates it on the 4,420 anomalous images without mix
anomalies of the 45 tasks other than the ropes, where it reports 72.7\%, against 33.3\% for a random choice.

We use the same images and kinds. The answer of \ours{} is the family of its rule with the highest violation score, an appearance rule if the appearance
violation is the largest, and each family is assigned to the anomaly type whose constraint it checks
(\cref{tab:types}). Detected and missed anomalies are both counted. The share of correct answers is 71.7\% (standard deviation 0.1 over the
five seeds of the rule selection), and 70.8\% on all 50 tasks, including the ropes, whose text rules are assigned to no type. The agreement
is high for quantity, length, placement and relation anomalies, but low for type anomalies: when one component is replaced by another, the
rule book usually reports a wrong count or size of the expected component rather than the replacement. Count and size rules give 79\% of the answers for type anomalies, whose agreement is 3.6\%.

\section{\texorpdfstring{Constants of the Method}{Constants of the Method}}
\label{sec:supp_constants}

\Cref{tab:allconstants} lists every constant of \ours{}. The significance level $\alpha$
determines the width of every normal range through \cref{eq:tolerance} and the tolerances of the appearance rules. The decision threshold 1
is the edge of these ranges, so it needs no value of its own. Besides $\alpha$, only $\eta$ and $\rho$ are constants of the method. All values
were fixed once for all datasets.

\paragraph{Sensitivity} \Cref{tab:sensitivity} varies $\eta$ and $\rho$. MVTec LOCO AD changes by at most 0.3 points and VID-AD by at
most 1.2 points.

\paragraph{Minimum number of images} On MVTec LOCO AD, 335 to 370 images per category have normal counts, so the minimum of 100 is never
needed. A VID-AD task keeps 40 of its 50 training images for learning, as 20\% are held out for rule selection; all 40 are used, so the count filter has no effect there. On MVTec AD, the zipper is
learned from the minimum of 100 images, and the toothbrush has only 48 learning images (80\% of 60), all of which are used.

\section{\texorpdfstring{Detection at the Decision Threshold}{Detection at the Decision Threshold}}
\label{sec:supp_detection}

\begin{table}[t]
  \centering
  \footnotesize
  \setlength{\tabcolsep}{2.4pt}
  \caption{\textbf{Detection at the decision threshold of 1} (\%). Each value counts test images classified as anomalous, that is,
    with an anomaly score above 1. FPR: share of the normal images classified as anomalous. Recall: share of the anomalous images classified
    as anomalous, for the logical anomalies, the structural anomalies, and all anomalies together. Precision: share of the images classified
    as anomalous that are anomalous. F1: harmonic mean of precision and recall (all). Means over the categories and the five rule-selection
    seeds.}
  \label{tab:detection}
  \begin{tabular}{lcccccc}
\toprule
& Normal & \multicolumn{3}{c}{Recall} & & \\ \cmidrule(lr){2-2} \cmidrule(lr){3-5}
& FPR & logical & structural & all & Precision & F1 \\
\midrule
\multicolumn{7}{l}{\emph{MVTec LOCO AD}} \\
Breakfast box & 27.8 & 100.0 & 94.4 & 97.1 & 85.5 & 91.0 \\
Juice bottle & 8.5 & 100.0 & 95.7 & 98.3 & 96.7 & 97.5 \\
Pushpins & 32.6 & 100.0 & 100.0 & 100.0 & 79.3 & 88.4 \\
Screw bag & 9.8 & 97.8 & 95.1 & 96.8 & 94.6 & 95.7 \\
Splicing connectors & 21.8 & 100.0 & 97.6 & 99.0 & 88.0 & 93.2 \\
\textbf{Mean} & 20.1 & 99.6 & 96.6 & 98.2 & 88.8 & 93.2 \\
\midrule
\multicolumn{7}{l}{\emph{VID-AD}} \\
White & 66.1 & 100.0 & -- & 100.0 & 77.4 & 87.1 \\
Cable & 64.7 & 97.4 & -- & 97.4 & 76.9 & 85.6 \\
Mesh & 71.4 & 99.9 & -- & 99.9 & 75.5 & 85.9 \\
Low light & 66.4 & 99.7 & -- & 99.7 & 77.4 & 86.9 \\
Blur & 66.4 & 99.2 & -- & 99.2 & 77.4 & 86.6 \\
\textbf{Mean} & 67.0 & 99.2 & -- & 99.2 & 76.9 & 86.4 \\
\midrule
MVTec AD & 15.7 & -- & 98.2 & 98.2 & 93.9 & 95.8 \\
VisA & 8.9 & -- & 93.0 & 93.0 & 92.6 & 92.7 \\
\bottomrule
\end{tabular}

\end{table}

\begin{table}[t]
  \centering
  \scriptsize
  \setlength{\tabcolsep}{1.9pt}
  \caption{\textbf{Component counts and segmentation errors.} Every count right: share of the training images whose component map
    has the given count of every component, for the first prompt of every component, for the prompts chosen without counts, and for the
    full method. Used: share of the training images that the rules are learned from. Image AUROC as in \cref{tab:ablation}.}
  \label{tab:counts}
  \begin{tabular}{lcccc@{\hspace{5pt}}cccc}
\toprule
& \multicolumn{3}{c}{Every count right (\%)} & Used & \multicolumn{4}{c}{Image AUROC (\%)} \\
\cmidrule(lr){2-4} \cmidrule(lr){6-9}
& First & w/o & Full & (\%) & First & w/o & w/o & Full \\
& prompts & counts & & & prompts & counts & filter & \\
\midrule
MVTec LOCO AD & 51.5 & 99.2 & 99.3 & 99.3 & 94.4 & 97.5 & 97.3 & 97.6 \\
VID-AD & 74.0 & 85.6 & 91.0 & 100.0 & 89.9 & 96.0 & 96.1 & 96.1 \\
\midrule
\quad Breakfast box & 3.1 & 97.4 & 98.9 & 98.9 & & & & \\
\quad Juice bottle & 60.0 & 100.0 & 100.0 & 100.0 & & & & \\
\quad Pushpins & 0.0 & 100.0 & 99.5 & 99.5 & & & & \\
\quad Screw bag & 97.8 & 98.6 & 98.1 & 98.1 & & & & \\
\quad Splicing connectors & 96.7 & 100.0 & 100.0 & 100.0 & & & & \\
\bottomrule
\end{tabular}

\end{table}

\begin{table}[t]
  \centering
  \footnotesize
  \caption{\textbf{Significance level and rule selection}, image-level AUROC (mean) and FPR at the decision threshold of 1 (\%).
    $\alpha$ sets every normal range and the share of held-out normal images that a kept rule may violate.}
  \label{tab:alpha}
  \begin{tabular}{lcccc}
    \toprule
    & \multicolumn{2}{c}{MVTec LOCO AD} & \multicolumn{2}{c}{VID-AD} \\ \cmidrule(lr){2-3}\cmidrule(lr){4-5}
    Setting & AUROC & FPR & AUROC & FPR \\
    \midrule
    $\alpha=0.01$ & 96.2 & 9.2 & 95.7 & 58.6 \\
    $\alpha=0.05$ (used) & 97.6 & 20.1 & 96.1 & 67.0 \\
    $\alpha=0.1$ & 97.7 & 29.4 & 96.7 & 74.5 \\
    w/o rule selection & 97.6 & 20.8 & 96.7 & 75.9 \\
    \bottomrule
  \end{tabular}
\end{table}

\begin{table}[t]
  \centering
  \scriptsize
  \caption{\textbf{Prompts of MVTec LOCO AD.} Candidate prompts of each component, in the order tried; the prompts used for the
    component maps are in bold.}
  \label{tab:prompts}
  \begin{tabular}{@{}l>{\raggedright\arraybackslash}p{0.68\linewidth}@{}}
\toprule
Component & Candidate prompts (used in bold) \\
\midrule
\multicolumn{2}{@{}l}{\emph{Breakfast box}} \\
tangerine & \textbf{orange}, tangerine, mandarin, clementine \\
nectarine & nectarine, peach, \textbf{apple}, green apple \\
cereals & \textbf{cereal}, granola, oat flakes, muesli \\
banana chips & banana chips, dried banana slices, \textbf{banana} \\
almonds & \textbf{almonds}, almond, nuts \\
lunch box & \textbf{plastic box}, lunch box, white plastic tray, food container \\
\midrule
\multicolumn{2}{@{}l}{\emph{Juice bottle}} \\
bottle & \textbf{glass bottle}, bottle, glass part of the bottle \\
cap & bottle cap, \textbf{bottle lid} \\
label & \textbf{label}, sticker, labels, paper label \\
fruit icon & \textbf{fruit icon}, fruit picture, fruit logo, fruit \\
liquid & juice, \textbf{liquid}, beverage, juice in the bottle \\
\midrule
\multicolumn{2}{@{}l}{\emph{Pushpins}} \\
pushpin & pins, \textbf{push pin}, pushpin, thumbtack \\
compartment & \textbf{compartment}, box compartment, square compartment, cell \\
storage box & plastic box, \textbf{storage box}, organizer box \\
\midrule
\multicolumn{2}{@{}l}{\emph{Screw bag}} \\
screw & \textbf{bolt}, screw, hex bolt, metal bolt \\
nut & \textbf{hexagonal nut}, hex nut, nut, metal nut \\
washer & \textbf{flat washer}, washer, flat washers, metal ring \\
bag & \textbf{plastic bag}, zip-lock bag, bag \\
\midrule
\multicolumn{2}{@{}l}{\emph{Splicing connectors}} \\
connector & \textbf{terminal block}, connector, \textbf{wire connector}, lever connector \\
cable & \textbf{cable}, wire, electric wire, cable between connectors \\
grid & \textbf{grid}, mesh, background grid \\
lever & orange lever, \textbf{orange tab}, orange clip \\
\bottomrule
\end{tabular}

\end{table}

The main paper reports the image-level AUROC, which does not depend on a threshold. \Cref{tab:detection} evaluates the decisions at
the threshold of 1 instead. This threshold follows from $\alpha$ and is the same for every dataset. The false positive rate (FPR) is the
share of the normal test images whose anomaly score exceeds it. On MVTec LOCO AD, the recall is 99.6\% on the logical and 96.6\% on
the structural anomalies, at an FPR of 20.1\%. The FPR is highest on the pushpins (32.6\%) and the breakfast box (27.8\%). On VID-AD, the
recall is 99.2\%, but 67.0\% of the normal test images also exceed the threshold. The rules of VID-AD are learned from 40 images
per task, compared with 335 to 370 images per category on MVTec LOCO AD. The FPR is 15.7\% on MVTec AD and 8.9\% on VisA.

\Cref{tab:alpha} shows how the decisions depend on $\alpha$, which sets the edge of every normal range and so the position of the
decision threshold of 1 among the normal values. A smaller $\alpha$ widens the ranges: at $\alpha=0.01$, the FPR falls to 9.2\% on MVTec
LOCO AD and 58.6\% on VID-AD, whereas the mean AUROC changes by at most 1.4 points. Rule selection changes the AUROC by at most 0.6 points, but without it, the FPR rises from 20.1\% to 20.8\% on MVTec LOCO AD and from 67.0\% to 75.9\% on VID-AD. The graph rules
alone exceed the threshold on 10.0\% of the normal test images of MVTec LOCO AD and detect 99.4\% of its logical anomalies; the
appearance rules alone exceed it on 11.1\%. On VID-AD, the graph rules exceed it on 45.0\% and the appearance rules on 50.5\% of the
normal test images.

\section{\texorpdfstring{Component Counts and Segmentation Errors}{Component Counts and Segmentation Errors}}
\label{sec:supp_counts}

The optional normal counts serve two purposes (\cref{sec:maps}). They guide the choice of prompts, and they select the training
images. A segmentation error, such as a missed instance or one split into two, changes the count of a component. \Cref{tab:counts} therefore
measures the share of training images whose component map has every given count.

Prompt selection on the normal images corrects most segmentation errors, even without counts. Without counts, the choice judges
each component against its most common count. On MVTec LOCO AD, the share of correctly counted training images rises from 51.5\% with the
first prompts to 99.2\% with the prompts chosen without counts. With the first prompts, no image of the pushpins and 3.1\% of the breakfast
box images have every count right. The given counts add 0.1 points on MVTec LOCO AD and 5.4 points on VID-AD. On MVTec LOCO AD, the
training filter then removes the remaining 0.7\% of wrongly counted images. On VID-AD, all 40 images per task are used, as fewer than
$n_{\min}=100$ are available. Of these, 9.0\% have a wrong count.

\Cref{tab:prompts} lists the candidate prompts of MVTec LOCO AD. The prompt used is often not the component's name: the
tangerines are segmented with ``orange'', the nectarine with ``apple'', the banana chips with ``banana'' and the screws with ``bolt''.
The connectors use two prompts together.

The AUROC follows the segmentation. With the first prompts, it drops by 3.2 points on MVTec LOCO AD and 6.2 points on VID-AD. Without
the counts or without the training filter, it drops by at most 0.3 points. On MVTec AD and VisA, which contain only structural anomalies,
the counts do not help. Without them, the AUROC is 98.7\% on MVTec AD and 97.5\% on VisA, compared with 97.5\% and 96.6\% with them.

\end{document}